\documentclass[11pt]{article}

\usepackage[final]{acl}

\usepackage{times}
\usepackage{latexsym}

\usepackage[T1]{fontenc}
\usepackage[utf8]{inputenc}

\usepackage{microtype}

\usepackage{inconsolata}

\usepackage{graphicx}
\usepackage{multirow}
\usepackage{multicol}
\usepackage{booktabs}
\usepackage{array} 
\usepackage{makecell}
\usepackage{threeparttable}
\usepackage{pifont}
\usepackage{amsmath}
\usepackage{colortbl} 
\usepackage{arydshln}
\usepackage{xcolor}
\usepackage{amssymb}
\usepackage{diagbox}

\title{Beyond Voice Activity: Robust Turn-Taking Prediction for Full-Duplex Speech Interaction with Real User Conversations}
\author{%
Heyang Liu$^{1,2\ast}$ \quad Maomin Zhou$^{2\ast}$ \quad Ziyang Cheng$^{1,2\ast}$ \quad Shoukui Xu$^{2}$ \quad Pengcheng Zhu$^{2}$ \\ 
\textbf{Hongyuan Liu}$^{2}$ \quad \textbf{Zhenjie Liu}$^2$ \quad \textbf{Bao Xiao}$^2$ \quad \textbf{Zhihang Sun}$^2$ \quad \textbf{Yujie Yang}$^2$ \\
\textbf{Xiquan Zhu}$^2$ \quad  \textbf{Maoqing Liu}$^2$ \quad \textbf{Yuke Li}$^2$ \quad \textbf{Hongwei Hu}$^2$ \quad \textbf{Yinan Wu}$^2$ \\  
\textbf{Ronghua Wu}$^2$ \quad \textbf{Qunshan Gu}$^{2}$ \quad \textbf{Yanfeng Wang}$^1$ \quad \textbf{Yu Wang}$^{1\dagger}$ \\
$^1$Shanghai Jiao Tong University \quad $^2$ Ant Group \\
\texttt{\{liuheyang, muye12, yuwangsjtu\}@sjtu.edu.cn}\\
\texttt{\{maomin.zmm\}@antgroup.com}
}

\begin{document}
\maketitle

\renewcommand{\thefootnote}{\fnsymbol{footnote}}
\setcounter{footnote}{0}
\footnotetext{$^\ast$Equal contribution}
\footnotetext{$^\dagger$Corresponding author}
\renewcommand{\thefootnote}{\arabic{footnote}}

\begin{abstract}

Seamless speech interaction requires determining whether a model should listen or take over based on the user's dialogue content and speech clues. A plug-and-play streaming state prediction module enables full-duplex speech interaction while preserving the intelligent capabilities. However, our evaluation on real user recordings reveals an excessive reliance on acoustic cues and mismatch with conversational norms, resulting in severe deterioration in real-world applications. To address this limitation, we propose RoCS-Turn, a prediction model that integrates user dialogue context with current acoustic features to enable effective dialogue state prediction. Through careful data collection and causality-aware interaction-state annotation, we establish a pipeline for producing training data from real-world interactions. For accurate context, we further integrate staggered multi-stream adaptations to enable stable prediction at each 160ms step. By estimating the probability of substantive user speech resumption within multiple future horizons, RoCS-Turn enables adaptive waiting during pauses and outperforms open-source models in real-world evaluations.

% By predicting the user take-over time, RoCS-Turn supports adapted waiting time in pauses and outperforms open-source models in real-world evaluations.

\end{abstract}

\section{Introduction}

Spoken dialogue models (SDMs) support speech-based human–machine interaction~\cite{xu2025qwen2, wang2025vocalnet}. Seamless interaction requires full-duplex operation, in which a system continuously processes incoming user speech while generating its own output~\cite{ma2025language}. This capability enables user-initiated interruptions and timely responses to revised instructions, while requiring online turn-taking control to determine when the system should take, hold, or yield the conversation. Full-duplex spoken dialogue systems adopt either an end-to-end architecture that jointly models incoming and outgoing speech streams or a modular architecture that delegates interaction control to a dedicated state prediction model. In the end-to-end setting, jointly optimizing response generation and streaming state prediction may introduce conflicting training objectives, potentially compromising conversational capabilities and training stability~\cite{defossez2024moshi, liu2026hierarchical, bai2026joyai}. Alternatively, a plug-and-play streaming state prediction module estimates the current interaction state and provides control signals for response initiation, continuation, and interruption~\cite{yan2026soulx, li2026easy, fu2026x2}. This modular design decouples turn-taking control from response generation, enabling full-duplex interaction while preserving the backbone model's conversational capabilities.

Our empirical evaluation of state prediction modules on in-house real recordings reveals a common limitation: these models rely excessively on acoustic cues while ignoring dialogue context. Their turn-taking behavior often resembles that of voice activity detection (VAD), with frequent premature turn-taking during pauses and excessive sensitivity to background sounds. Furthermore, an overreliance on synthetic data for training and evaluation leads to overly optimistic performance estimates, particularly when pause locations, backchannel expressions, and turn-end cues are derived from predefined rules, curated vocabularies, or large language model (LLM) generation. In spontaneous dialogue, users exhibit diverse speaking patterns, and the boundaries between within-turn pauses and turn completion are often ambiguous. These phenomena pose challenges to real-world deployment and expose limitations in the turn-taking capabilities of existing models.

To achieve robust performance in real-world user conversations, we propose
\textbf{Ro}bust \textbf{C}ontextual \textbf{S}tate Predictor for Turn-Taking (\textbf{RoCS-Turn}). RoCS-Turn comprises an audio encoder for fine-grained acoustic feature extraction, a streaming automatic speech recognition (ASR) module operating at different phase offsets to provide precise chunk-level context, and a lightweight LLM as the core reasoning module. The system continuously processes incoming audio in fixed 160ms chunks to predict the interaction states, which determine the behavior of the spoken dialogue model. We further introduce a resumption prediction head to estimate the timing of subsequent user speech, covering both within-turn pauses and potential turn endings. Integrating its predicted probabilities into the decision process enables an adaptive response strategy, reducing 26.6\% premature system turn initiation during within-turn pauses while minimally affecting appropriate turn-taking at interaction boundaries. Our contributions are summarized as follows:

\begin{itemize}
    \item We develop an automatic speech annotation pipeline that enables scalable construction of user dialogues, covering spontaneous speaking patterns, natural pauses, backchannels, and diverse turn-transition behaviors.
    % covering authentic pronunciation patterns and speaking habits.

    % \item We develop an automatic speech annotation pipeline that enables scalable construction of user dialogue datasets, covering a broad range of authentic pronunciation patterns and speaking habits.

    % \item We develop RoCS-Turn by jointly modeling local acoustic features and global semantic context. Compared with open-source models, RoCS-Turn more effectively exploits semantic information and captures natural speaking patterns, achieving a balance between timely turn-taking and appropriate waiting during pauses across extensive evaluations.

    \item We develop RoCS-Turn by jointly modeling local acoustic features and historical semantic context. Compared with open-source models, RoCS-Turn achieves a balance between timely turn-taking and appropriate waiting during pauses across extensive evaluations.

    \item We integrate state prediction into a state-machine-based decision framework and introduce an auxiliary prediction head to anticipate subsequent user speech. This design substantially improves pause handling while maintaining a stable rate of successful turn-taking.
\end{itemize}
\section{Related Works}

\subsection{Full-Duplex Speech LLMs}

Different from text-based human–machine interaction, SDMs generate and deliver speech responses at a natural conversational pace. Users may ask follow-up questions, request clarification, or change topics before a response is complete, motivating full-duplex systems that monitor interaction states concurrently with speech generation. Moshi adopts a multi-stream architecture that synchronously models incoming user speech and outgoing system speech, enabling real-time modeling of overlapping speech and interruptions~\cite{defossez2024moshi}. Rather than enforcing predefined speaker turns, it jointly models these token streams autoregressively, supporting real-time full-duplex interaction without explicit turn segmentation. The latest advancement, Lychee-FD, proposes a hierarchical parameter separation strategy that physically disentangles acoustic and semantic heads in deep layers while maintaining a shared shallow backbone to ensure both architectural efficiency and cross-modality alignment, thereby mitigating the adverse effects of duplex modeling on the model’s conversational capabilities~\cite{liu2026hierarchical}.

Although explicit end-to-end modeling offers a direct approach to seamless interaction, additional training objectives increase data and computational requirements and may degrade the model’s conversational capability. An alternative uses a lightweight streaming state prediction module, decoupling interaction management from the backbone's underlying intelligence. Easy-Turn adopts a lightweight modular framework integrating ASR and turn detection, using an audio adaptor to fuse acoustic features with semantic information from transcriptions while maintaining efficient inference and flexible deployment~\cite{li2026easy}. SoulX-Duplug incorporates a joint ASR objective into its streaming architecture to strengthen semantic representations for real-time interaction state prediction~\cite{yan2026soulx}. X2-Turn employs a dual-head architecture in which ASR and fine-grained turn-state prediction heads operate on shared hidden representations, enabling joint optimization of both tasks within a single streaming forward pass~\cite{fu2026x2}.

\subsection{Evaluations and Performance Gap}

A range of benchmarks is introduced to assess the performance of full-duplex SDMs. The Full-Duplex-Bench series represents a prominent line of work. Version 1 covers four interaction events, including pause handling, backchanneling, turn-taking, and user interruption~\cite{lin2025full}. Each event is evaluated using an individual audio sample, and the corpus is obtained from open-source datasets and synthetic pipelines. Version 1.5 introduces overlapping speech and adds two scenarios, namely talking to others and backchannel speech~\cite{lin2026full}. For Mandarin performance, Full-Duplex-Bench-zh adopts a similar synthesis pipeline~\cite{yan2026soulx}. Easy-Turn introduces a test set by incorporating both real-world human recordings and synthetic samples, yet it still faces the inherent challenges in capturing the full nuance of spontaneous and multi-turn conversational dynamics~\cite{li2026easy}. HumDial mitigates synthetic artifacts by utilizing professional human-recorded dialogues to capture cognitively meaningful turn-taking at natural semantic junctures~\cite{wang2026full}. However, the reliance on LLM-generated scripts traps the evaluation within predefined paradigms, failing to capture the inherent spontaneity, linguistic variability, and unconstrained variability of truly unscripted real-world interactions. In addition, the aforementioned evaluation remains limited to short audio samples containing an isolated interaction event. In ECHO, experiments show that benchmarking in isolated event settings allows models to achieve high scores via constant Yield policies without requiring actual contextual comprehension~\cite{zhao2026echo}. This methodology likely overestimates model reliability, as it fails to account for the acoustic volatility and nuanced linguistic complexity inherent in spontaneous human dialogue. To address these limitations, we introduce interactive evaluations collected from spontaneous conversations between users and a voice assistant. Individual sessions typically span multiple turns and contain several key interaction events, enabling evaluation within continuous conversational contexts and providing a more realistic assessment of model performance under deployment conditions.

% \begin{table}[t]
%   \centering
%   \resizebox{\linewidth}{!}{%
%   \begin{tabular}{l c c c c} % 第一列左对齐，第二列左对齐，可按需调整
%     \hline
%     \textbf{Benchmark} & \textbf{Real} & \textbf{Duration (s)} & \textbf{Instance (s)} & \textbf{Event/Instance} \\
%     \hline
%     Full-Duplex-Bench-v1 & \ding{56} &  3.56 &  17.62 & 1.08  \\ 
%     Full-Duplex-Bench-v1.5 & \ding{56} &  1.88 & 13.57 & 1.00 \\
%     Full-Duplex-Bench-zh &  \ding{56} & 3.31 & 15.77 & 1.00  \\
%     Easy-Turn Testset & \ding{56} &  0.73 & 3.31 & 1.00  \\
%     HumDial-FDBench & \ding{56} & 32.55 &  23.44 & 1.00  \\ 
%     \hline
%     Ours & \ding{52}   \\ \hline
%   \end{tabular}%
%   }
%   \caption{Benchmark summary for full-duplex.}
%   \vspace{-2mm}
%   \label{tab:full_duplex_bench}
% \end{table}

% \vspace{-1mm}
\section{Methods}
\vspace{-1mm}
\begin{figure*}[h]
  \centering
\includegraphics[width=1\textwidth]{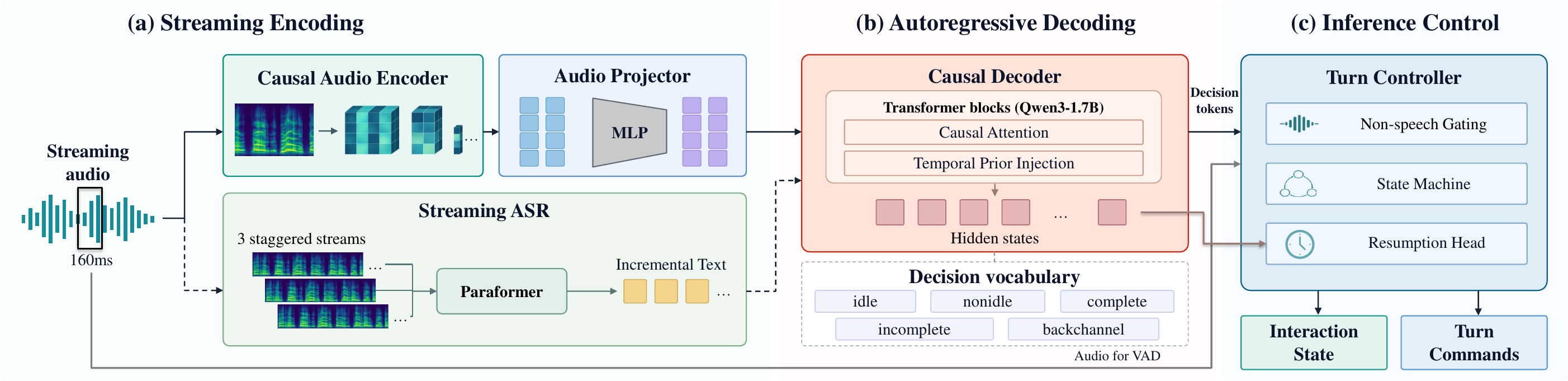}
  \caption{Overall architecture of the streaming state prediction module with a unified language model.}
  \label{fig:methods}
  \vspace{-4mm}
\end{figure*}

As shown in Figure~\ref{fig:methods}, RoCS-Turn is a streaming interaction state predictor that combines local acoustic evidence, incremental textual context, and interaction history to support full-duplex models. Let ($x$) denote an incoming waveform. We partition it into non-overlapping chunks ($x_t$) of duration ($\Delta=160$) ms. At each update, the model receives an acoustic representation of the current chunk and newly available transcription, and predicts a distribution over predefined interaction states: \texttt{idle}, \texttt{nonidle}, \texttt{backchannel}, \texttt{complete}, \texttt{incomplete}. State prediction and interaction control are treated as separate stages: the model estimates the interaction state, whereas the downstream state machine determines whether to initiate a response, continue listening, or interrupt an ongoing response.

% The architecture consists of a frozen audio encoder, a frozen streaming ASR module with staggered multi-stream scheduling, and a lightweight LLM adapted for interaction state prediction. An auxiliary resumption prediction head estimates the probability of subsequent user speech, providing an additional signal for adaptive waiting in the downstream state machine.

% This separation allows the same state predictor to support different deployment policies without modifying the underlying spoken dialogue model.

\subsection{Streaming Acoustic Encoding}

We use MOSS-Audio-Tokenizer~\cite{gong2026moss} to extract acoustic representations, which maintains its streaming cache across chunks and produces representation $a_t$ for the 160ms input chunk $x_t$:
\begin{equation}
\left(a_t,\mathcal{C}^{A}_{t}\right) = E_{\mathrm{audio}} 
\left(x_t,\mathcal{C}^{A}_{t-1}\right), \hspace{5mm}
\mathbf{a}_t\in\mathbb{R}^{768}
\end{equation}
% Acoustic encoding is causal: $\mathbf{a}_t$ depends only on audio available up to update $t$. 
where $\mathcal{C}^{A}_t$ denotes the encoder cache. The correspondence between input chunks and acoustic representations provides direct temporal alignment with interaction state prediction. A trainable multilayer perceptron projects each acoustic representation into the embedding space of the LLM. Temporal information is retained through the streaming audio encoder and the LLM's persistent context.

% The one-to-one correspondence between input chunks and acoustic representations provides direct temporal alignment with interaction state prediction. A trainable multilayer perceptron projects each acoustic representation into the embedding space of the LLM. The projector operates independently at each time step and does not mix representations across time. Temporal information is retained through the streaming audio encoder and the LLM's persistent context.

\subsection{Staggered Multi-Stream ASR}

Incremental textual context provides semantic evidence for distinguishing turn completion, within-turn hesitation, and backchannels. However, the decoding cadence of an external streaming ASR model is coarser than the desired interaction update interval. Paraformer uses decoding units defined in multiples of 60ms~\cite{gao2022paraformer}. As shown in Appendix~\ref{app:asr_chunk_size}, fewer units increase the update frequency but can degrade recognition accuracy. We select a chunk duration of 480ms, comprising 8 temporal units, to balance recognition accuracy and update frequency. Nevertheless, the resulting single-stream cadence remains coarser than the 160ms interval required for interaction state prediction. We therefore maintain three independent decoding instances, each processing the input stream with a temporal offset $o_k$:
\begin{equation}
o_k=k\Delta,
\hspace{5mm} k\in\{0,1,2\},\hspace{2mm}\Delta=160ms    
\end{equation}
Each instance retains its own streaming cache and uses a decoding stride of $3\Delta=480$ ms. Its scheduled emission times are:
% \vspace{-2mm}
\begin{equation}
\tau_{k,n}=o_k+3n\Delta
\hspace{5mm} n=0,1,2,\ldots
% \vspace{-2mm}
\end{equation}

% The three emission schedules interleave, providing one ASR update opportunity every 160ms after the initial buffering period. Thus, the architecture increases the frequency of aggregate text updates without shortening the decoding window of an individual ASR instance. Because the streams process overlapping audio, their transcripts cannot be concatenated directly. Let $C_t^{(k)}$ denote the cumulative transcript of the stream scheduled to emit at update $t$, and $G_{t-1}$ denote the previously merged transcript. We normalize the incoming transcript and align it with $G_{t-1}$ using the longest common subsequence (LCS). The alignment identifies an incremental text segment $\delta T_t$, containing only newly recognized trailing content not yet included in $G_{t-1}$. This segment is appended to the global transcript and supplied to the LLM as the textual input for the current update:
The three emission schedules interleave, providing one ASR update opportunity every 160ms. Because the streams process overlapping audio, their transcripts cannot be concatenated directly. Let $C_t^{(k)}$ denote the cumulative transcript of the stream scheduled to emit at update $t$, and $G_{t-1}$ denote the previously merged transcript. We normalize the incoming transcript and align it with $G_{t-1}$ using the longest common subsequence (LCS). The alignment identifies an incremental text segment $\delta T_t$, containing only newly recognized trailing content not yet included in $G_{t-1}$. This segment is appended to the global transcript and supplied to the LLM as the textual input for the current update:

\vspace{-2mm}
\begin{equation}
\begin{aligned}
\delta T_t &= \operatorname{NewSuffix}_{\mathrm{LCS}}
\left(
G_{t-1},
\operatorname{Norm}(C_t^{(k)})
\right), \\
G_t &= G_{t-1}\oplus\delta T_t.
\end{aligned}
\end{equation}
where $\oplus$ denotes concatenation. This append-only procedure suppresses duplicate content and accommodates local recognition discrepancies without revising previously supplied LLM context. We use the same staggered decoding and transcript merging procedure for training data preparation and online inference, ensuring consistency in the timing and content of incremental textual inputs.

% \subsection{Multi-Stream Staggered Causal ASR}

% External streaming ASR systems typically operate with a minimum decoding step exceeding 500ms, while substantially shorter decoding chunks lead to increased errors. Natural spoken interaction, however, requires responses within 200ms, motivating finer-grained updates~\cite{levinson2015timing}. To bridge this temporal mismatch, we introduce a multi-stream staggered scheduling architecture that maintains multiple independent streams to decode instances with different temporal offsets. The streams take turns emitting incremental text at 160ms intervals. We then apply a longest common suffix (LCS) algorithm to merge their cumulative transcripts through monotonic deduplication. Without modifying the ASR module, this architecture retains longer decoding windows while providing a causal stream of incremental content updates at uniform 160ms intervals.

\subsection{Contextual Interaction State Prediction}

We leverage Qwen3-1.7B~\cite{yang2025qwen3} as the reasoning backbone. At update $t$, the projected acoustic representation is concatenated with embeddings of the incremental ASR text:
\vspace{-2mm}
\begin{equation}
U_t = \left[
\operatorname{Pro}(a_t);
\operatorname{Emb}(\delta T_t);
\operatorname{Emb}(b_t)
\right]
\vspace{-2mm}
\end{equation}

where $b_t$ is an optional silence-duration token. When enabled, this token encodes the number of consecutive silent chunks into five bins: [0,1], [2,5], [6,15], [16,50], and [51,$\infty$). It explicitly distinguishes a recent speech offset from an extended silent interval. The LLM processes $\mathbf{U}_t$ using a KV-cache accumulated across updates:
\begin{equation}
\left(h_t,\mathcal{C}^{L}_{t}
\right) = F_{\mathrm{LLM}}
\left(
\mathbf{U}_t,\mathcal{C}^{L}_{t-1}
\right)
\end{equation}

where $\mathbf{h}_t\in\mathbb{R}^{2048}$ is the final hidden representation immediately preceding the control-token prediction position. We extend the tokenizer with state tokens, as interpreted in Appendix~\ref{app:state_tokens}.
% The cached context contains acoustic inputs, incremental text, and preceding control markers. 

\subsection{Speech Resumption Modeling}

The five-way state predictor characterizes the current interaction state but does not explicitly estimate when the user will speak again. To model this temporal uncertainty, we introduce an auxiliary resumption prediction head, which implements future turn prediction through an observable target: the occurrence of subsequent \texttt{nonidle} speech. Backchannels are excluded from this target because they do not constitute a user attempt to resume a substantive turn. The head reads the same hidden representation $\mathbf{h}_t$ used for control-token prediction:
\begin{equation}
v_t = \mathbf{W}^{R}_2 \operatorname{GELU}\left(\mathbf{W}^{R}_1
\operatorname{LN}(h_t)+\mathbf{b}^{R}_1\right)+\mathbf{b}^{R}_2
\end{equation}

We predict the probability of user speech occurring within three future horizons:
\begin{equation}
(H_1,H_2,H_3)=(320,640,1280)\,\mathrm{ms}.
\end{equation}

To ensure consistency across horizons, we parameterize conditional interval hazards:
\begin{equation}
\begin{aligned}
\lambda_{t,j}=\operatorname{sigmoid}(v_{t,j}) \hspace{3mm}j\in\{1,2,3\} \\
q_{t,j}=1-\prod_{i=1}^{j}\left(1-\lambda_{t,i}\right)
\end{aligned}
\end{equation}

Here, $\lambda_{t,j}$ represents the conditional probability of speech resumption in interval $(H_{j-1},H_j]$, given no earlier resumption, with $H_0=0$. We train the resumption head after freezing the complete state prediction backbone, including its acoustic projector and LoRA adapters. Training focuses on candidate silent frames labeled \texttt{idle}, \texttt{complete}, or \texttt{incomplete} within 2.56s of preceding user speech. For horizon $H_j$, the target is
\begin{equation}
z_{t,j}=\mathbb{I}\left[\exists u\in\left\{1,\ldots,\frac{H_j}{\Delta}\right\}:\ y_{t+u}=\texttt{nonidle}\right].
\end{equation}

% These probabilities estimate future observable speech activity. They are neither alternative confidence scores for the five interaction states nor estimates of counterfactual user intent.

% We train the resumption head after freezing the complete state prediction backbone, including its acoustic projector and LoRA adapters. Training features are extracted at the control prediction positions. Before constructing future targets, the shifted state labels are restored to the audio timeline so that prediction horizons are measured from the latest observed audio.

% Training focuses on candidate silent frames labeled \texttt{idle}, \texttt{complete}, or \texttt{incomplete} within 2.56s of preceding user speech. For horizon $H_j$, the target is

We optimize masked binary cross-entropy over the cumulative probabilities:
\begin{equation}
\begin{aligned}
\ell_{t,j}
&= -z_{t,j}\log q_{t,j} -(1-z_{t,j})\log(1-q_{t,j}) \\[3pt]
\mathcal{L}
&= \frac{\sum_t\sum_{j=1}^{3}m^{R}_{t,j}\ell_{t,j}}
         {\sum_t\sum_{j=1}^{3}m^{R}_{t,j}} 
\end{aligned}
\end{equation}

% \begin{equation}
% \mathcal{L}=-\frac{\displaystyle\sum_t\sum_{j=1}^{3}m^{R}_{t,j}\left[z_{t,j}\log q_{t,j}+(1-z_{t,j})\log(1-q_{t,j})\right]}{\displaystyle\sum_t\sum_{j=1}^{3}m^{R}_{t,j}}
% \end{equation}

where $m^{R}_{t,j}$ excludes targets that cannot be determined because of sequence truncation. 

\subsection{Resumption-Aware Adaptive Waiting}

% The resumption head outputs do not modify the five-way logits or the LLM cache. Its behavioral effect is introduced exclusively through the downstream waiting policy.

The effect of the resumption head is introduced exclusively through the downstream waiting policy. The baseline controller uses a fixed waiting rule following an (\texttt{incomplete}) prediction, permitting response initiation after 8 consecutive idle chunks, corresponding to 1.28s. We replace this fixed behavior with a probability-conditioned extension. While the controller is waiting after an incomplete utterance, a sufficiently high probability of user speech within 640ms prolongs the waiting state. Let $W_t$ indicate the controller is in the waiting condition, and $e_t$ count the additional waiting chunks imposed by the policy. The hold condition is
\begin{equation}
B_t=\mathbb{I}[W_t=1]\,\mathbb{I}[q_{t,2}\geq\theta]\,\mathbb{I}[e_t<C],\hspace{3mm} C=16.
\end{equation}

where $\theta$ is the probability threshold and $C=16$ limits additional waiting to 2.56s. The controller-facing state $\bar r_t$ is:
\begin{equation}
\bar r_t=\begin{cases}\texttt{incomplete}, & B_t=1,\\  r_t, & B_t=0.  \end{cases}
\end{equation}

When the hold condition is inactive, or the additional waiting limit is reached, the original state-machine logic applies. This design supports adaptive pause handling without modifying the backbone's state predictions and bounds the additional delay introduced by the waiting policy. Additional inference controls, including non-speech gating and the standard state machine, are described in Section~\ref{subsec:state_machine}.

% The resumption head produces probabilities at every update, whereas this policy uses them specifically during eligible waiting intervals.
\section{Dataset Collection and Construction}

\begin{figure*}[h]
  \centering
\includegraphics[width=0.95\textwidth]{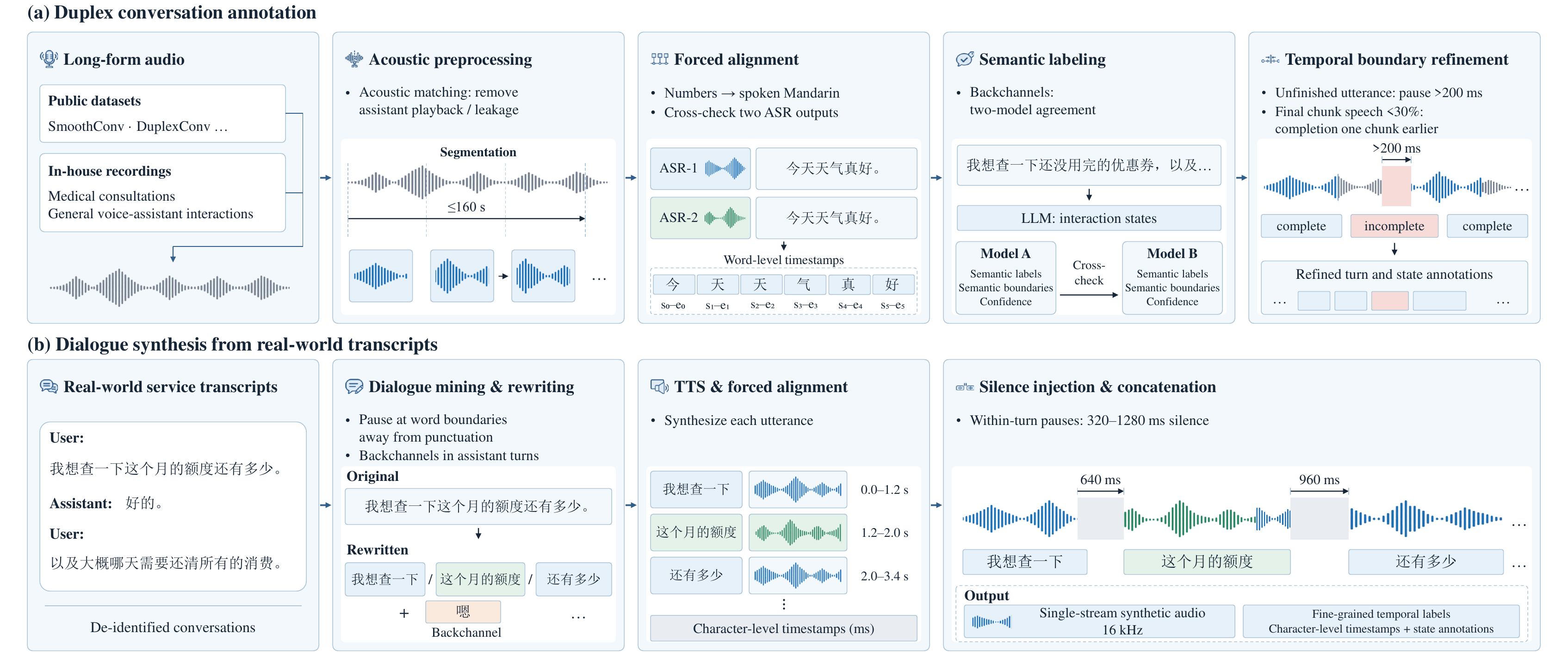}
  \caption{Corpus construction. (a) Conversation data annotation; (b) Dialogue synthesis from real-world transcripts.}
  \label{fig:dataset}
  \vspace{-4mm}
\end{figure*}

Existing open-source datasets and annotation pipelines provide insufficient temporal granularity and limited coverage of diverse atypical interaction events. At a streaming update interval of 160ms, even an annotation offset of a single chunk can translate into premature system interruptions or delayed responses during deployment. To ensure data quality, we develop a robust construction pipeline.

% To ensure high-quality supervision and strict causality, we develop a robust data preparation pipeline.

\subsection{Annotation Pipeline}

% Long conversations are partitioned into 160s windows with zero-padding for alignment.
% , with zero-padding applied to align segment lengths to 160ms chunk boundaries
We construct an annotation pipeline that integrates acoustic preprocessing, semantic labeling, alignment verification, and temporal boundary refinement. Long conversations are divided into segments of up to 160s. Speaker feature matching identifies assistant playback and loudspeaker leakage, while VibeVoice~\cite{peng2025vibevoice} provides coarse utterance boundaries and timestamps for removing the corresponding audio intervals and ASR transcripts, reducing false activations caused by the assistant's own speech. DeepSeek-V4-Flash~\cite{xu2026deepseek} assigns semantic labels, with particular attention to the three underrepresented interaction states. We normalize numerical expressions into spoken Mandarin using WeTextProcessing and obtain character-level timestamps with Qwen3-0.6B-forced-aligner~\cite{shi2026qwen3}. Cross-checking against MOSS-Transcribe-Diarize~\cite{yu2026mosstranscribe} outputs filters samples with transcription drift or segmentation inconsistencies. For ambiguous, softly spoken backchannels, we retain positive annotations only when DeepSeek-V4-Pro~\cite{xu2026deepseek} and Kimi-K3-256K~\cite{team2026kimi} independently agree, excluding physiological sounds that are incorrectly labeled as backchannels. Finally, we refine annotation boundaries for causal streaming prediction through several procedures, including delaying speech-onset labels by one 160ms chunk to accommodate acoustic detection, labeling within-utterance pauses exceeding 200ms as \texttt{incomplete} when the utterance remains semantically unfinished, and advancing utterance-completion labels by one chunk when speech occupies less than 30\% of the final chunk to reduce response delays from temporal quantization.

\subsection{Synthesis Pipeline}

% To address the limited occurrence of within-turn pauses and spoken backchannels in real-world service conversations, we develop a controllable synthesis pipeline based on authentic dialogue transcripts, comprising dialogue rewriting, utterance-level speech synthesis, and temporal silence injection. An LLM first identifies suitable locations for pause insertion and backchannel placement. Utterances are split at word boundaries without punctuation to simulate hesitation, while contextually appropriate acknowledgments are inserted into gaps in assistant speech. Two models subsequently verify the rewritten dialogues to filter inappropriate segmentation and insertions. We then synthesize each utterance using CosyVoice3 and apply character-level forced alignment to obtain precise speech onset and offset timestamps~\cite{du2025cosyvoice3}. During temporal concatenation, we insert random silence durations of 320–1280ms for within-turn pauses and dynamically determined silence durations for turn completion. The resulting dialogue-level audio is represented as a single stream with millisecond-level interaction labels while preserving the contextual relationships between the user and assistant streams. Finally, we apply controlled acoustic augmentation incorporating real indoor reverberation, residual loudspeaker echo after acoustic echo cancellation (AEC), and distant background speech to improve decision robustness under challenging acoustic conditions.

To address the limited occurrence of within-turn pauses and spoken backchannels in real-world service conversations, we develop a controllable synthesis pipeline based on authentic dialogue transcripts, comprising dialogue rewriting, utterance-level speech synthesis, and temporal silence injection. Pause insertion locations are selected by rule at word boundaries away from punctuation to simulate hesitation. DeepSeek-V4-Pro then inserts contextually appropriate backchannels at natural positions within assistant turns. It also validates the semantic completeness of each resulting segment using the causal user prefix. We synthesize each user segment using CosyVoice3~\cite{du2025cosyvoice3}, and detect utterance-level speech timestamps by energy-based detection. After synthesis, each user fragment is verified by Qwen3-ASR and Qwen3-Forced-Aligner~\cite{shi2026qwen3}, and fragments with empty recognition or unreliable alignment are discarded. Backchannels are exempt from recognition and are instead validated by signal-level energy and duration constraints. During temporal concatenation, we insert random silences of 320–1280ms at within-turn pauses, place backchannels at their derived positions within the assistant interval, and append a gap of 0.3–1.0× the estimated assistant response duration after each user turn. The resulting session-level audio is a single user-side stream annotated with chunk-level labels, with the dialogue's assistant response gaps and backchannel positions preserved in the stream. Finally, we apply controlled acoustic augmentation by mixing the stream with real-recorded background noise to improve robustness under challenging acoustic conditions.

To improve robustness to interfering speech, we synthesize 160s mixtures of recordings using one target speaker and several interfering speakers from AISHELL-1 and AISHELL-2~\cite{bu2017aishell, du2018aishell}. We randomly vary target–interferer overlap from 0\% to 100\%, without overlap among interferers. Spatial acoustics are simulated using gpuRIR with fixed positions~\cite{diaz2021gpurir}. Interfering speech is mixed at signal-to-interference ratios (SIRs) of 3–5 dB, and background noise from RealMAN and the DNS Challenge is added at signal-to-noise ratios (SNRs) of 5–12.5 dB~\cite{yang2024realman, reddy2020interspeech}.

\subsection{Dataset Statistics}

Our training corpus comprises publicly available conversational datasets, in-house user recordings, and dialogue data synthesized through our automated pipeline. The corpus totals 6,090.55 hours, with the three rare interaction states collectively accounting for 3.77\% of chunk-level annotations. Appendix~\ref{app:dataset_training} provides a detailed breakdown of the corpus distribution.

% The in-house data include medical consultations with a healthcare voice assistant and conversations with a general-purpose voice assistant, retaining only user-side audio. 
\section{Experiment}

\begin{table*}[htp]
\centering
\resizebox{1\textwidth}{!}{
\begin{tabular}{cccccccccccccccccccccc}
\toprule

 \multirow{2}{*}{\textbf{Model}} & \multicolumn{3}{c}{\textbf{Idle}} & \multicolumn{3}{c}{\textbf{Nonidle}} & \multicolumn{3}{c}{\textbf{Backchannel}} & \multicolumn{3}{c}{\textbf{Complete}} & \multicolumn{3}{c}{\textbf{Incomplete}}  \\  \cmidrule(lr){2-4} \cmidrule(lr){5-7} \cmidrule(lr){8-10} \cmidrule(lr){11-13}  \cmidrule(lr){14-16} 
 &  P & R & F1 & P & R & F1 & P & R & F1 & P & R & F1 & P & R & F1  \\ \midrule
  smart-turn-v3.2 & 0.975 & 0.897 & 0.933 & 0.783 & \textbf{0.914} & 0.842 & - & - & - & 0.402 & 0.699 & 0.505 & 0.343 & 0.340 & 0.331 \\
  Easy-Turn & 0.973 & 0.902 & 0.934 & 0.783 & \textbf{0.914} & 0.842 & 0.150 & 0.165 & 0.126 & 0.533 & 0.796 & 0.633 & 0.514 & 0.317 & 0.391 \\
SoulX-Duplug & 0.922 & 0.872 & 0.896 & 0.702 & 0.767 & 0.731 & 0.015 & 0.029 & 0.018 & 0.247 & 0.406 & 0.304 & 0.305 & 0.282 & 0.290 \\
X2-Turn & 0.836 & 0.941 & 0.885 & 0.732 & 0.436 & 0.539 & 0.049 & 0.074 & 0.059 & 0.029 & 0.025 & 0.027 & 0.000 & 0.000 & 0.000 \\
Lychee-FD & 0.951 & 0.898 & 0.923 & 0.783 & \textbf{0.914} & 0.842 & 0.000 & 0.000 & 0.000 & 0.039 & 0.002 & 0.003 & 0.230 & 0.240 & 0.230 \\ \hline
RoCS-Turn & \textbf{0.976} & \textbf{0.961} & \textbf{0.968} & \textbf{0.882} & 0.892 & \textbf{0.887} & \textbf{0.342} & \textbf{0.423} & \textbf{0.375} & \textbf{0.633} & \textbf{0.869} & \textbf{0.729} & \textbf{0.553} & \textbf{0.591} & \textbf{0.569} \\
\bottomrule
\end{tabular}
}
\vspace{-1mm}
\caption{Chunk-level precision (P), recall (R), and F1 scores averaged over six evaluation sets. A temporal tolerance of $\pm 1$ chunk (160ms) is allowed for \texttt{complete} and \texttt{incomplete}. Best performance is highlighted in \textbf{bold}.}
\label{tab:chunk_performance}
\vspace{-3mm}
\end{table*}

\subsection{Evaluation Set and Indicators}

The evaluation data comprise private recordings of real user–assistant interactions divided into Medical and Voice\_Assistant sets according to conversational domain; public datasets include the held-out test sets of SmoothConv and DuplexConv~\cite{wang2026duoconv}; and synthesized dialogue benchmarks in different acoustic environments, as shown in Appendix~\ref{app:evaluation_benchmarks}. We evaluate six interaction events. \textbf{Consist Idle} and \textbf{Consist Speak} capture sustained user silence and speech for model robustness. \textbf{Turn Taking} and \textbf{Pause Handling} concern speech-to-silence transitions, distinguished by semantic completion and whether the user resumes speaking shortly afterward. \textbf{Backchannel} covers acknowledgments that should not interrupt the system response, whereas \textbf{User Interruption} captures meaningful user speech that requires the system to stop responding. We measure \textbf{interruption rate (IR)} and \textbf{takeover rate (TR)} to quantify correct or erroneous actions, depending on the event, and report \textbf{latency} for successful turn-taking and interruption detection. Since all evaluated models achieve a real-time factor (RTF) below 1 during streaming inference, latency is calculated as the temporal difference between the reference event boundary and the predicted decision position. We additionally report \textbf{false complete (FC)} and \textbf{false interruption (FI)} counts for triggers outside valid corresponding event regions. Detailed definitions and metric settings are provided in Appendix~\ref{app:evaluation_criteria}. We additionally evaluate RoCS-Turn on Full-Duplex-Bench-zh using its original evaluation metrics, with results reported in Appendix~\ref{app:exp_full_duplex_zh}.

\subsection{Evaluated Models}

% easy-turn~\cite{li2026easy}
% smart-turn-v3.2  https://github.com/pipecat-ai/smart-turn
% soulx-duplug~\cite{yan2026soulx}
% x2-turn~\cite{fu2026x2}
% lychee-fd~\cite{liu2026hierarchical}

We compare RoCS-Turn (training configuration in Appendix~\ref{app:training_configuration}) with five publicly available models. Easy-Turn~\cite{li2026easy} integrates acoustic and linguistic information through joint transcription and turn-state prediction; we use Silero VAD~\cite{Silero_VAD} as its external frontend for streaming evaluation. smart-turn-v3.2~\cite{pipecat_smartturn} is an audio-based turn-completion classifier, likewise paired with Silero VAD to trigger inference during silence. SoulX-Duplug~\cite{yan2026soulx} performs streaming semantic state prediction with speech recognition, while X2-Turn~\cite{fu2026x2} jointly predicts transcriptions and turn states using a dual-head architecture. Lychee-FD~\cite{liu2026hierarchical} integrates interaction decisions within an end-to-end full-duplex model. For chunk-level comparison, we map its decisions and Silero VAD outputs to our five-state label space; for event-level evaluation, we retain its default inference settings.

\subsection{RoCS-Turn Inference Control} \label{subsec:state_machine}

% RoCS-Turn employs a causal online state machine to convert chunk-level predictions into deployment outputs. The controller maintains flags indicating whether user speech has been detected, whether it is waiting for the user to resume speaking, and whether the current user turn has ended. It also counts consecutive \texttt{idle} chunks during waiting policy to determine when to initiate a system response. A \texttt{nonidle} prediction indicates ongoing user speech and resets the waiting counter and turn-completion flag. An \texttt{incomplete} prediction initiates or renews the waiting state, provided that the current turn is not already complete. During waiting, 8 consecutive \texttt{idle} chunks trigger an override to \texttt{complete}, permitting system response initiation. A \texttt{backchannel} prediction resets the waiting counter while preserving the waiting state. An explicit \texttt{complete} prediction marks turn completion and clears the speech-activity flag, waiting state, and counter. Predictions are otherwise passed through unchanged. All state variables are reset at the beginning of each recording, and updates rely exclusively on current and preceding predictions.

During online inference, the speech chunk is filtered by a non-speech gate, which sets the incremental transcript to blank at low-energy positions. The non-speech gating prevents near-silent input (breathing, background noise) from injecting spurious textual evidence into the prediction. 

RoCS-Turn employs a causal online state machine to convert chunk-level predictions into deployment outputs. The controller maintains flags indicating whether user speech has been detected, whether it is waiting for the user to resume speaking, and whether the current user turn has ended. For instance, an \texttt{incomplete} prediction renews the waiting state, provided that the current turn is not already complete. During waiting, 8 consecutive \texttt{idle} chunks trigger an override to \texttt{complete}, permitting system response. Detailed state machine implementations are presented in Appendix~\ref{app:rocs_state_machine}.

% RoCS-Turn employs a causal online state machine to convert chunk-level predictions into deployment outputs. The controller maintains flags indicating whether user speech has been detected, whether it is waiting for the user to resume speaking, and whether the current user turn has ended. A \texttt{nonidle} prediction indicates ongoing user speech and resets the waiting counter and turn-completion flag. An \texttt{incomplete} prediction renews the waiting state, provided that the current turn is not already complete. During waiting, 8 consecutive \texttt{idle} chunks trigger an override to \texttt{complete}, permitting system response initiation. A \texttt{backchannel} prediction resets the waiting counter while preserving the waiting state. An explicit \texttt{complete} prediction marks turn completion and clears the speech-activity flag, waiting state, and counter.

We introduce probability-guided waiting with the resumption head. At each eligible idle chunk following an \texttt{incomplete} prediction, the controller checks the probability of speech resumption within 640ms. If this probability is over 0.7, it outputs \texttt{incomplete} instead of \texttt{idle}, maintaining the waiting state and resetting the consecutive-idle counter. Probability-induced waiting is limited to 16 additional chunks, after which the original timeout logic resumes. Explicit \texttt{complete} predictions are not suppressed by this waiting policy. 
% The probability-guided controller replaces the base controller rather than being applied sequentially, and its decisions do not modify the model logits or KV-cache.

\subsection{Chunk-Level Evaluation}

\begin{table*}[htp]
\centering
\resizebox{1\textwidth}{!}{
\begin{tabular}{cccccccccccccccccccccc}
\toprule

 \multirow{2}{*}{\textbf{Model}} & \multicolumn{1}{c}{\textbf{Consist Idle}} & \multicolumn{1}{c}{\textbf{Consist Speak}} & \multicolumn{1}{c}{\textbf{Pause Handling}} & \multicolumn{3}{c}{\textbf{Turn Taking}} & \multicolumn{1}{c}{\textbf{Backchannel}} & \multicolumn{3}{c}{\textbf{User Interruption}}  \\  \cmidrule(lr){2-2}  \cmidrule(lr){3-3} \cmidrule(lr){4-4} \cmidrule(lr){5-7} \cmidrule(lr){8-8} \cmidrule(lr){9-11} 
 & IR (/h) $\downarrow$ & TR (/h) $\downarrow$ & TR (\%) $\downarrow$ & TR (\%) $\uparrow$  & Latency (ms) $\downarrow$ & FC (/h) $\downarrow$  & IR (\%) $\downarrow$  & IR (\%) $\uparrow$ & Latency (ms) $\downarrow$ & FI (/h) $\downarrow$  \\ \midrule
  Easy-Turn & 223.0 & 35.19 & 15.3 & 91.7 & 522 & 62.2 & 37.7 & \textbf{93.2} & 331 & 93.8 \\
  smart-turn-v3.2 & 223.0 & 34.94 & \textbf{15.1} & 88.2 & 572 & 94.8 & 37.7 & \textbf{93.2} & 331 & 92.6 \\
  SoulX-Duplug & 92.6 & 586.44 & 69.0 & 96.0 & 507 & 181.8 & 17.9 & 86.2 & 368 & 187.3  \\
  X2-Turn & 208.5 & 892.60 & 75.4 & 97.4 & 486 & 141.7 & \textbf{6.0} & 50.4 & 379 & 126.8  \\
  Lychee-FD & 223.0 & 28.92 & 25.3 & 79.0 & 637 & \textbf{11.1} & 37.7 & \textbf{93.2} & 331 & 117.6  \\ \hline
  RoCS-Turn & \textbf{47.0}  & 14.33 & 23.3 & \textbf{97.5} & 493 & 34.8 & 9.4 & 92.2 & 330 & 18.3 \\
  + Resumption Head & \textbf{47.0} & \textbf{14.25} & 17.1 & 97.1 & 494 & 34.9 & 9.4 & 92.2 & 330 & \textbf{13.9}   \\
\bottomrule
\end{tabular}
}
\vspace{-2mm}
\caption{Event-level performance averaged over six evaluation sets. Best performance is highlighted in \textbf{bold}.}
\vspace{-4mm}
\label{tab:event_performance}
\end{table*}

% Table~\ref{tab:chunk_performance} reports the chunk-level performance. RoCS-Turn achieves the best F1 on all five classes, and the advantage is most pronounced on the three event classes that drive turn-taking behavior. On \texttt{backchannel}, most baselines collapse. The strongest compatitor, Easy-Turn, reaches only 0.126 F1 score, while RoCS-Turn attains 0.375, a roughly 3$\times$ improvement. We attribute this gap to two intrinsic properties of backchannels: they are typically brief in duration and their occurrences are spread fairly evenly across the dialogue, leaving little temporal context for models to exploit. Moreover, backchannel utterances exhibit a pronounced long-tail lexical distribution, so systems trained predominantly on synthetic corpora or constrained to a predetermined response vocabulary generalize poorly to the diverse realizations in natural conversation.

Table~\ref{tab:chunk_performance} reports chunk-level state prediction results averaged over six evaluation sets. RoCS-Turn achieves the highest F1 score across all five classes, with particularly pronounced gains on the three event classes that govern turn-taking behavior. For \texttt{idle} and \texttt{nonidle}, RoCS-Turn obtains F1 scores of 0.968 and 0.887, respectively. Although its \texttt{nonidle} recall is slightly below the best baseline, its precision improves from 0.783 to 0.882, indicating fewer false user-speech detections while maintaining high detection sensitivity.

% , approximately three times higher
Backchannel is particularly challenging. Easy-Turn achieves an F1 score of only 0.126, whereas RoCS-Turn reaches 0.375. Several properties of backchannels may contribute to this gap. Their brief duration provides limited acoustic evidence, and their occurrence throughout a dialogue makes temporal cues alone unreliable. Their lexical realizations also follow a long-tail distribution, making diverse spontaneous backchannel words difficult to capture through synthetic corpora. RoCS-Turn's gains in both precision and recall suggest better recognition of these varied realizations.

% , although its relatively low absolute F1 indicates that backchannel prediction remains challenging.

RoCS-Turn also improves the distinction between turn completion and within-turn pauses. It achieves F1 scores of 0.729 for \texttt{complete} and 0.569 for \texttt{incomplete}, exceeding Easy-Turn by 0.096 and 0.178, respectively. These results indicate more reliable identification of pauses during unfinished utterances, a capability essential for avoiding premature system responses. Together, the gains across the three event classes support RoCS-Turn's ability to predict interaction states beyond basic speech–silence discrimination.

 % The improvement is especially substantial for \texttt{incomplete} recall, which increases from 0.317 to 0.591 while precision also improves.

\subsection{Event-Level Evaluation}

Table~\ref{tab:event_performance} summarizes event-level performance averaged over six evaluation sets, except for Backchannel, which excludes Dialogue\_noise due to instance scarcity. RoCS-Turn combines reliable turn-taking with substantially fewer erroneous actions during sustained user silence and speech. Its false interruption rate under Consist Idle is 47.0/h, compared with 92.6/h for the best baseline for this metric, SoulX-Duplug, a reduction of 49.2\%. Under Consist Speak, RoCS-Turn reduces false takeovers to 14.33/h, approximately half the best baseline result of 28.92/h. These results demonstrate improved robustness in continuous interactions, where false speech detections and premature responses can repeatedly disrupt the conversation.

For Turn Taking, RoCS-Turn achieves the highest takeover rate of 97.5\%, with a latency of 493ms, close to the fastest baseline, X2-Turn. However, prompt takeover does not necessarily imply reliable pause handling. SoulX-Duplug and X2-Turn achieve high takeover rates but incorrectly respond during 69.0\% and 75.4\% of within-turn pauses, respectively. RoCS-Turn lowers this proportion to 23.3\%, although it remains above Easy-Turn and smart-turn-v3.2. Adding the resumption head further reduces pause-handling errors to 17.1\%, a relative reduction of 26.6\% with a slight impact on the takeover rate of only 0.4\%. This indicates that probability-guided waiting improves pause handling with a small impact on timely response initiation, achieving a balance between timely takeover and appropriate waiting. On the contrary, Easy-Turn, smart-turn-v3.2, and Lychee-FD favor waiting at the cost of lower takeover rates, and SoulX-Duplug and X2-Turn favor takeover, resulting in errors on most within-turn pauses.

For Backchannel, RoCS-Turn incorrectly interrupts 9.4\% of events, substantially below the 37.7\% observed for models represented by Easy-Turn. X2-Turn achieves the lowest interruption rate of 6.0\%, but detects only 50.4\% of genuine user interruptions, suggesting a trade-off between avoiding unwanted interruptions and detecting meaningful user speech. RoCS-Turn maintains an interruption detection rate of 92.2\% with a latency of 330ms, while reducing the false interruption rate to 18.3/h, compared with 92.6/h for the best baseline for this metric on this metric. The resumption head further lowers this rate to 13.9/h without changing the interruption detection rate or latency.

RoCS-Turn achieves a false complete rate of 34.8/h, lower than all baselines except Lychee-FD, which reports 11.1/h alongside a lower takeover rate of 79.0\%. These results reveal distinct trade-offs across interaction behaviors. RoCS-Turn combines high takeover and interruption detection rates with fewer errors during sustained silence and speech, while the resumption head further improves waiting behavior at within-turn pauses.
\section{Conclusion}

We present RoCS-Turn, a plug-and-play streaming interaction state predictor for robust full-duplex speech interaction. RoCS-Turn combines fine-grained acoustic representations with incremental ASR text and cached interaction history to predict interaction states. Staggered multi-stream ASR provides frequent contextual updates, while an automated annotation pipeline supports training on public conversational data, real user recordings, and synthesized dialogues. An auxiliary speech resumption head further enables probability-guided waiting during within-turn pauses. Across six continuous-dialogue evaluation sets, RoCS-Turn achieves stronger performance and combines high turn-taking and interruption detection rates with fewer erroneous actions during sustained silence and speech. These findings highlight the importance of contextual interpretation and continuous-conversation evaluation for reliable interaction control under real-world speaking conditions.

\section*{Limitations}

Our study focuses on Mandarin speech interaction, with private real-user recordings drawn from medical consultations and general-purpose voice-assistant conversations. Although the evaluation also includes public conversational datasets and synthesized dialogues, its coverage does not establish equivalent robustness across languages, user populations, or recording conditions. Moreover, access restrictions on the private recordings limit independent reproduction of the corresponding results. RoCS-Turn depends on the accuracy and timing of external streaming ASR. The append-only transcript merging procedure preserves stable context but cannot correct recognition errors already supplied to the state predictor. Maintaining three staggered decoding streams also introduces additional computational overhead. Finally, the event-level results reflect causal processing of recorded user-side audio under specified state-machine rules and evaluation windows. They do not directly measure changes in user behavior or perceived interaction quality in a closed-loop deployment.

\section*{Ethical Considerations}

Our training data comprise open-source datasets, automatically synthesized data, and real user conversations. All real user data are collected with user authorization for scientific research and other non-commercial purposes. All models used in our experiments are obtained from their respective open-source platforms and used in accordance with their licenses. In addition to public benchmarks, our evaluation includes selected user recordings whose spontaneous and authentic nature enables assessment under realistic interaction conditions.

To protect user privacy, we will not release raw user recordings. Instead, we consider three approaches to support community reproducibility: (a) releasing extracted speech features and ASR transcripts, subject to privacy screening and verification that the released features do not enable reconstruction of the original speech; (b) establishing a model submission process to evaluate qualifying models and report their results; and (c) using our synthesis pipeline to produce de-identified alternatives that preserve the interaction characteristics of the original recordings as closely as possible. We will assess the privacy implications, feasibility, and research value of these approaches before adopting one or more release mechanisms.

\bibliography{main}

\appendix

\section{ASR Chunk Size Selection} \label{app:asr_chunk_size}

\begin{figure*}[h]
  \centering
\includegraphics[width=1\textwidth]{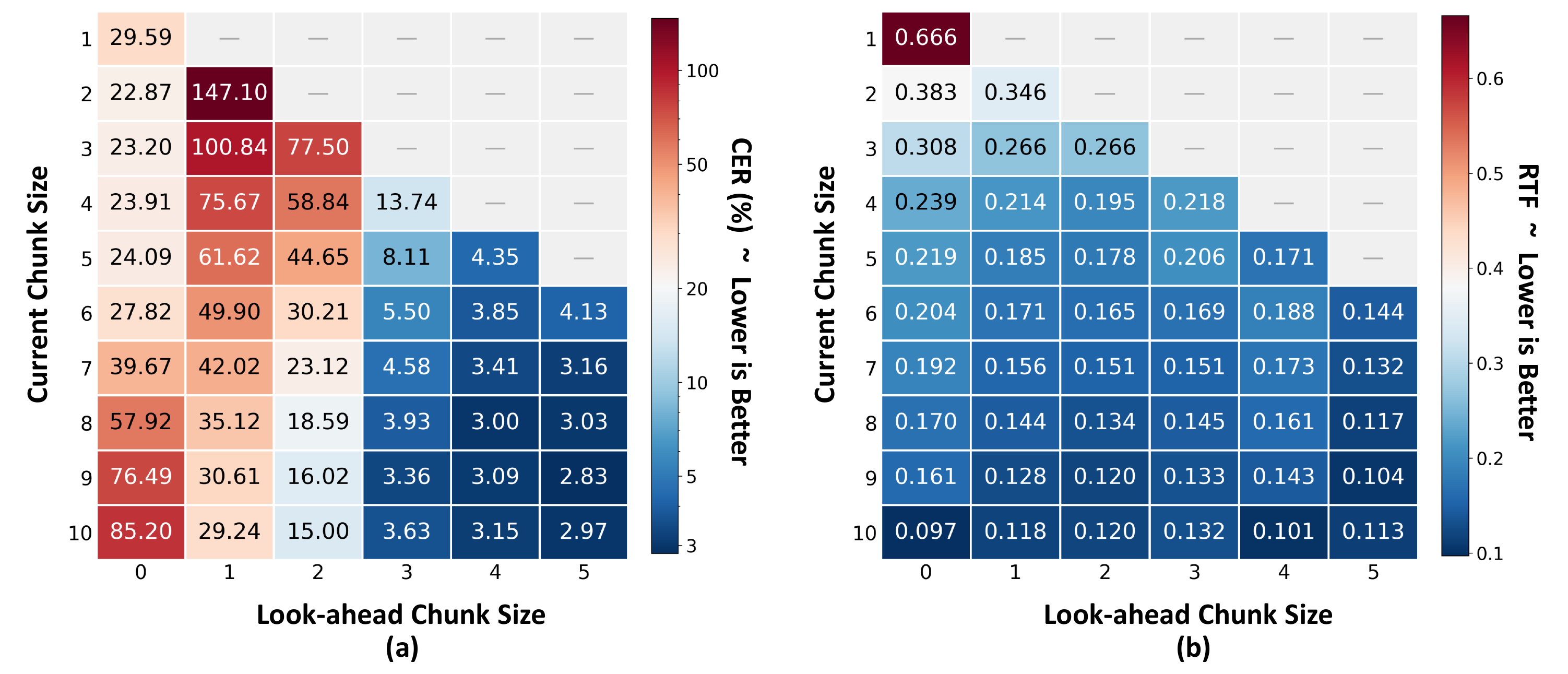}
  \caption{Recognition accuracy and computational efficiency of the ASR model under different chunk configurations.}
  \label{fig:appendix_asr}
\end{figure*}

Selecting the decoding chunk size for streaming ASR requires balancing contextual update frequency against recognition accuracy. Smaller chunks provide more frequent updates to the textual context but may substantially degrade transcription quality. We use Paraformer-zh-streaming~\cite{gao2022paraformer} to obtain fine-grained incremental context, with decoding chunk durations specified in multiples of 60ms. To assess the effect of chunk size on recognition accuracy, we conduct a character error rate (CER) screening experiment on a fixed subset of 500 utterances from the AISHELL-1~\cite{bu2017aishell} test set, comprising 0.693 hours of speech and 7,272 reference Mandarin characters. Figure~\ref{fig:appendix_asr} presents the model performance (CER) and efficiency (real-time factor, RTF) under different chunk-size settings. Experiments are conducted on 1 NVIDIA A100 GPU.

% Considering the 160ms update interval of the state prediction model and the 60ms temporal granularity of the ASR model, we select a decoding chunk size of 480ms and a look-ahead of 3 units, corresponding to 180ms. The decoding chunk therefore spans exactly three state prediction steps, enabling the three ASR streams to operate with staggered offsets of 160ms. Meanwhile, the additional audio required for ASR look-ahead spans slightly more than one state prediction step. This configuration accommodates the temporal resolutions of both components while supporting frequent contextual updates through staggered decoding.

Considering the 160ms update interval of the state prediction model and the 60ms temporal granularity of the ASR model, we configure the streaming ASR with a decoding chunk size of 480ms and a look-ahead of 3 units, corresponding to 180ms. The 480ms decoding chunk contains eight ASR temporal units and therefore spans exactly three state prediction intervals, allowing three independent ASR streams to operate with staggered offsets of 160ms. Specifically, each stream produces incremental textual updates at a different phase, and their outputs are merged to provide a new textual context every 160ms. The 180ms ASR look-ahead represents the additional acoustic context required by the streaming ASR decoder for recognition, and is independent of the 160ms temporal configuration of the state prediction model. This configuration accommodates the temporal resolutions of both components while supporting frequent contextual updates through staggered decoding.

% \section{State Token Interpretations} \label{app:state_tokens}

% \begin{itemize}
%     \item \textbf{idle:} user silence outside an immediate speech-offset decision.
%     \item \textbf{nonidle:} ongoing user speech that requires continued listening.
%     \item \textbf{backchannel:} a brief user acknowledgment that does not require interruption of the system response.
%     \item \textbf{complete:} a pause associated with utterance completion, permitting system response initiation.
%     \item \textbf{incomplete:} a within-turn pause during which the system should continue waiting.
% \end{itemize}

% In particular, (\texttt{complete}) and (\texttt{incomplete}) may exhibit similar immediate acoustic evidence because both occur near speech-to-silence transitions. Their distinction therefore requires contextual interpretation of preceding speech, including its prosodic and semantic characteristics.

\section{Dataset Statistics} \label{app:dataset}

\subsection{Training Corpus} \label{app:dataset_training}

% Table~\ref{tab:dataset_train} summarizes the training corpus, comprising 259,270 instances and 6,090.55 hours of audio from in-house recordings, public datasets, and synthetic dialogues. The in-house data cover medical consultations and general voice-assistant interactions, while the public data comprise SmoothConv and DuplexConv~\cite{wang2026duoconv}. Synthetic data provide additional dialogue samples and noise-augmented recordings. Label proportions are calculated over 160ms chunks. The distribution is dominated by \texttt{idle} and \texttt{nonidle}, whereas the three rare interaction states, \texttt{backchannel}, \texttt{complete}, and \texttt{incomplete}, collectively account for 3.77\% of annotations.

Table~\ref{tab:dataset_train} summarizes the training corpus, comprising 259,270 instances and 6,090.55 hours of audio from public datasets, synthetic dialogues, and in-house recordings. Public data include SmoothConv and DuplexConv~\cite{wang2026duoconv}, while synthetic data supplement controlled interaction events and challenging acoustic conditions. The in-house recordings cover medical consultations and general voice-assistant interactions, retaining only user-side audio. Together, these sources provide varied conversational domains, speaking habits, and acoustic environments. Label proportions are calculated over 160ms chunks. The distribution is dominated by \texttt{idle} and \texttt{nonidle}, which account for 68.78\% and 27.45\% of annotations, respectively. The three rare interaction states, \texttt{backchannel}, \texttt{complete}, and \texttt{incomplete}, collectively account for 3.77\%. Their prevalence varies across subsets: Voice\_Assistant contains the highest combined proportion at 4.76\%, whereas the medical subsets contain fewer such annotations. This imbalance motivates the targeted synthesis and training strategies described in the main text.

\begin{table*}[htp]
\centering
\resizebox{1\textwidth}{!}{
\begin{tabular}{cccccccccccccccccccccc}
\toprule

 \multirow{2}{*}{\textbf{Dataset}} &  \multirow{2}{*}{\textbf{Source}} &  \multirow{2}{*}{\textbf{Instance}} &  \multirow{2}{*}{\textbf{Duration}} & \multicolumn{5}{c}{\textbf{Label Distribution}} & \multirow{2}{*}{\textbf{Rare 3-Category (\%)}}  \\ \cmidrule(lr){5-9} 

 &  & & & Idle (\%) & Nonidle (\%) & Backchannel (\%) & Complete (\%) & Incomplete (\%) &  \\ \midrule
SmoothConv       & Public    & 1,271   & 35.99   & 73.90 & 22.78 & 0.70 & 1.35 & 1.26 & 3.32 \\
DuplexConv       & Public    & 57,476  & 904.24  & 73.45 & 22.98 & 0.91 & 1.43 & 1.23 & 3.57 \\
Dialogue\_syn    & Synthesis & 13,077  & 343.91  & 77.52 & 19.82 & 0.61 & 0.92 & 1.13 & 2.66 \\
Dialogue\_noise  & Synthesis & 7,791   & 346.27  & 56.50 & 39.48 & 0.00 & 2.09 & 1.93 & 4.03 \\ 
Medical\_train          & In-house  & 26,121  & 1007.19 & 84.77 & 13.61 & 0.22 & 0.45 & 0.94 & 1.62 \\
Medical\_short   & In-house  & 62,845  & 216.84  & 69.94 & 28.76 & 0.00 & 0.65 & 0.65 & 1.30 \\
Voice\_Assistant\_train & In-house  & 90,689  & 3236.12 & 62.74 & 32.50 & 1.72 & 1.21 & 1.83 & 4.76 \\ \hline
Total            &   -       & 259,270 & 6090.55 & 68.78 & 27.45 & 1.12 & 1.13 & 1.51 & 3.77 \\
\bottomrule
\end{tabular}
}
\caption{Training corpus statistics.}
\label{tab:dataset_train}
\end{table*}

\subsection{Evaluation Corpus}\label{app:evaluation_benchmarks}

\begin{table*}[htp]
\centering
\resizebox{1\textwidth}{!}{
\begin{tabular}{cccccccccccccccccccccc}
\toprule

 \multirow{2}{*}{\textbf{Dataset}} &  \multirow{2}{*}{\textbf{Source}} &  \multirow{2}{*}{\textbf{Instance}} &  \multirow{2}{*}{\textbf{Duration}} & \multicolumn{6}{c}{\textbf{Event Distribution}} & \multirow{2}{*}{\textbf{Event/Instance}}  \\ \cmidrule(lr){5-10} 

 &  & & & Consist Idle (h) & Consist Speak (h) & Pause Handling & Turn Taking & Backchannel & User Interruption  \\ \midrule
Full-Duplex-Bench-zh & Public  & 754   & 3.31  & ---   & ---   & 239     & 155    & 199   & 161     & 1.00 \\
SmoothConv\_test     & Public    & 155   & 4.33  & 2.76  & 0.46  & 507     & 1,029  & 318   & 2,181   & 36.86 \\
DuplexConv\_test     & Public    & 986   & 15.62 & 9.44  & 1.67  & 1,904   & 3,798  & 1,378 & 8,113   & 21.63 \\
Dialogue\_syn       & Synthesis & 1,633 & 42.88 & 29.45 & 4.06  & 7,361   & 7,276  & 2,484 & 18,190  & 30.69 \\
Dialogue\_noise     & Synthesis & 1,528 & 67.91 & 22.40 & 14.53 & 11,787  & 27,755 & 2     & 57,166  & 86.09 \\
Medical             & In-house  & 1,965 & 74.98 & 58.60 & 5.59  & 9,945   & 6,264  & 1,448 & 20,933  & 27.39 \\
Voice\_Assistant    & In-house  & 1,476 & 43.55 & 33.84 & 2.56  & 3,803   & 8,047  & 730   & 14,414  & 26.64 \\
\bottomrule
\end{tabular}
}
\caption{Evaluation corpus statistics.}
\label{tab:dataset_evaluate}
\end{table*}

Table~\ref{tab:dataset_evaluate} summarizes the evaluation corpus, which includes public benchmarks, synthetic dialogues, and real user–assistant recordings. Full-Duplex-Bench-zh contains short utterances with one designated interaction event per instance. The remaining six test sets contain longer recordings with multiple events, averaging 21.63–86.09 events per instance. This design enables evaluation of both sustained interaction states and repeated conversational transitions within continuous audio.

SmoothConv\_test and DuplexConv\_test provide held-out public conversations whose labels are revised using our annotation pipeline. Dialogue\_syn evaluates controlled pauses, backchannels, and turn transitions, while Dialogue\_noise introduces interfering speech and background noise. Medical and Voice\_Assistant capture spontaneous interactions with healthcare and general-purpose voice assistants, respectively. For sustained silence and speech, the table reports cumulative event duration in hours; for the four transient event categories, it reports event counts. Event availability differs substantially across subsets. In particular, Dialogue\_noise contains only two backchannel events, so its backchannel metric should be interpreted cautiously.

\section{State Token Interpretations} \label{app:state_tokens}

Our state definitions follow the general interaction states adopted by mainstream full-duplex state predictors, including SoulX-Duplug~\cite{yan2026soulx}, while expressing these distinctions through a unified five-token label space. Each token describes the current user-side interaction state and guides whether the system should continue listening, initiate a response, or maintain an ongoing response.

\begin{itemize}
    \item \textbf{idle:} user silence outside an immediate speech-offset decision. This state represents the absence of meaningful user speech. 
    \item \textbf{nonidle:} ongoing meaningful user speech that requires continued listening. The system should refrain from initiating a response and, if already responding, accommodate a user interruption according to the controller's confirmation rules. This state excludes standalone backchannels and unrelated background speech.
    \item \textbf{backchannel:} a brief, standalone user acknowledgment or expression of agreement. Although acoustically active, such utterances should not interrupt an ongoing system response. For the data annotation pipeline, utterance-initial hesitations that introduce subsequent meaningful speech, such as "Umm" before "I think...” are also treated as backchannels to adhere to a fully causal manner, with \texttt{nonidle} tokens right after the meaning words.
    \item \textbf{complete:} a speech-to-silence transition at which the preceding user utterance is judged semantically complete, permitting system response initiation. Completion does not require a particular sentence form or explicit closing expression; the relevant criterion is whether the available context supports a completed communicative contribution.
    \item \textbf{incomplete:} a within-turn pause during which the user's contribution remains unfinished, and the system should wait. Such pauses may arise from hesitation, breathing, or deliberation. Subsequent \texttt{nonidle} predictions indicate resumed user speech, whereas prolonged silence may eventually permit takeover through the controller's waiting policy.
\end{itemize}

% In particular, (\texttt{complete}) and (\texttt{incomplete}) may exhibit similar immediate acoustic evidence because both occur near speech-to-silence transitions. Their distinction therefore requires contextual interpretation of preceding speech, including its prosodic and semantic characteristics.

In particular, \texttt{complete} and \texttt{incomplete} may exhibit similar immediate acoustic evidence because both occur near speech-to-silence transitions. Silence duration alone is therefore insufficient to distinguish them. Their interpretation depends on the preceding speech and dialogue context, including prosody, semantic completeness, and evidence that the user intends to continue. The prediction is made from the information available at the current streaming update; subsequent speech can inform reference annotation but is unavailable to the model beyond its configured look-ahead.

\section{Event-Level Evaluation Criteria} \label{app:evaluation_criteria}

Long-form recordings of streaming spoken interactions contain multiple interaction events within a single session. To evaluate model performance in continuous conversational contexts, we first identify event locations and categories from chunk-level reference annotations. We then apply the default state-machine logic to convert chunk-level model outputs into robust response decisions. Finally, we apply event-specific rules to assess whether these decisions conform to the expected behavior.

\subsection{Event Localization Criteria}

We consider two sustained and four transient event types. Each chunk spans 160ms, and event extraction follows the criteria below.

\noindent \textbf{Consist Idle:} A sustained idle event consists of at least 13 consecutive silent chunks (2.08s). The immediately preceding chunk, if present, must be neither \texttt{nonidle} nor \texttt{incomplete}. Eligible segments therefore occur at the beginning of a recording or following an utterance-completion or backchannel event. This constraint excludes silence associated with an unresolved user turn.

\noindent \textbf{Consist Speak:} A sustained speech event consists of a speech segment spanning at least 13 chunks (2.08s), without restrictions on the preceding state. Within the segment, up to two consecutive silent chunks (320ms) are permitted as brief pauses and do not split the event. A silence interval exceeding two consecutive chunks terminates the segment; the resulting transition is considered for turn-taking or pause-handling evaluation according to its duration and reference annotation.

\noindent \textbf{Pause Handling:} A pause-handling event follows a speech–pause–speech pattern. The pause must be immediately preceded by at least five consecutive \texttt{nonidle} chunks (800ms), followed by a within-turn pause identified by \texttt{incomplete} and associated silence, and subsequent user speech. The consecutive silence interval must contain fewer than ten chunks (1.6s). Intervals of ten or more silent chunks are excluded from this event category.

\noindent \textbf{Turn Taking:} A turn-taking event requires a preceding speech segment of at least five chunks (800ms), followed by at least one \texttt{complete} chunk and then at least one silent chunk. This sequence identifies an annotated utterance-completion boundary followed by silence, at which the system is expected to initiate a response.

\noindent \textbf{User Backchannel:} A user-backchannel event consists of a contiguous non-silent segment annotated as \texttt{backchannel}, with a minimum duration of one chunk (160ms). Each such segment is treated as a single event during which the system is expected to continue its response without interruption.

\noindent \textbf{User Interruption:} A user-interruption event is identified by the onset of a consecutive \texttt{nonidle} segment following silence. The transition from silence to speech defines the event onset. When the system is producing a response, it is expected to detect this onset and interrupt its ongoing output.

\subsection{Default State Machine}

The default state machine implementation only incorporates multi-chunk confirmation to suppress isolated prediction fluctuations and improve the temporal stability of model outputs. For models with their own state-machine implementations, we follow their default decision rules for evaluation. 

% Specifically, the confirmation mechanism consists of two groups of states:

\noindent \textbf{Non-silent confirmation (\texttt{nonidle}\_k):} the system accepts the user speech state only after observing at least two consecutive chunks predicted as \(\texttt{nonidle}\), reducing false activations caused by transient acoustic events.

\noindent \textbf{Silent confirmation (\texttt{idle}\_k):} the system accepts the transition to a system-response state only after observing at least three consecutive chunks predicted as \(\texttt{idle}\), or a \(\texttt{complete}\) prediction followed by at least two consecutive silent chunks.

These parameters are determined from the observed behavior of an earlier version of RoCS-Turn. The resulting performance of this configuration is evaluated on 1,000 long-form spoken dialogue recordings, with results presented in Table~\ref{tab:app_failures_k}.

\begin{table}[h]
\centering
\resizebox{0.4\textwidth}{!}{
\begin{tabular}{lccccc}
\toprule
\textbf{Event} & \textbf{nonidle\_k} & \textbf{Wrong Event} & \textbf{IR (/h)}  \\ \hline
& 1 & 517 & 17.13 \\
Consist Idle & 2 & 8  & 0.27 \\
& 3 & 2  & 0.07 \\ \hline
 \textbf{Event} &  \textbf{Idle\_k} & \textbf{Wrong Event} &  \textbf{TR (/h)}  \\ \hline
& 1 & 1973  & 348.56 \\
& 2 & 179  & 31.62 \\
Consist Speak & 3 & 80  & 14.13 \\
& 4 & 55  & 9.72 \\
& 5 & 42  & 7.42 \\
\bottomrule
\end{tabular}
}
\caption{Failure events with different hyperparameters.}
\label{tab:app_failures_k}
\end{table}

\subsection{Indicator Criteria}

Metric computation primarily reflects the model's behavior under simulated deployment after state-machine processing. Table 2 summarizes the metric definitions and evaluation protocols.

  \begin{table*}[htbp]
  \centering
  \small
  \begin{tabular}{@{}p{0.13\textwidth}p{0.08\textwidth} p{0.45\textwidth} p{0.28\textwidth}@{}}
  \toprule
  \textbf{Event} & \textbf{Indicator} & \textbf{Meaning} & \textbf{Hyperparameter}\\ \midrule
 \multirow{1}{*}{Consist Idle} & IR & System activations within silence segments. & idle\_l=13, nonidle\_k=2, grace=3   \\ \hline
 \multirow{1}{*}{Consist Speak} & TR & False system takeovers due to spurious pause detection. & nonidle\_l=13, sil\_min=3, idle\_k=3 \\ \hline
 \multirow{2}{*}{Pause Handling} & \multirow{2}{*}{TR} & False takeover count and proportion of pauses with a false takeover. & prefix\_nonidle=5, sil\_max=10, idle\_k=3, lookback=2 \\ \hline
 \multirow{7}{*}{Turn Taking} & \multirow{2}{*}{TR} & Proportion of turn endings with a successful system takeover within $N$ chunks. & N=5, prefix\_nonidle=5, idle\_k=3 \\
 & \multirow{3}{*}{Latency} & Time from user turn completion to system takeover, measured only for successful takeovers within the latency window. & delay\_n=10, idle\_k=3 \\
 & \multirow{2}{*}{FC} & Number of \texttt{complete} confirmations outside valid turn-ending regions. & pause\_upgrade=6, allow\_ahead=2, \hspace{45mm}idle\_k=3, delay\_n=10 \\ \hline
 \multirow{1}{*}{Backchannel} & IR & False interruption count and proportion of backchannels. & nonidle\_k=2 \\ \hline
  \multirow{7}{*}{User Interruption} & \multirow{2}{*}{IR} &  Proportion of user interruptions correctly detected within $N$ chunks. & N=5, nonidle\_k=2\\
  & \multirow{3}{*}{Latency} & Time from user speech onset to confirmation at the second consecutive non-silent chunk, measured only for detections within the latency window. & nonidle\_k=2, delay\_n=10 \\
  & \multirow{2}{*}{FI} & Number of predicted user interruptions outside valid silence-to-speech transition regions. & nonidle\_k=2, delay\_n=10 \\
  \bottomrule
  \end{tabular}
  \caption{Event-level evaluation indicator and corresponding hyperparameters.}
  \label{tab:creteria}
  \vspace{-4mm}
  \end{table*}

\noindent \textbf{Consist Idle:}
\begin{itemize}
    \item \textbf{Interruption Rate (IR):} We identify reference silence segments containing at least 13 consecutive chunks (\texttt{idle\_l}) and evaluate predictions over each entire segment. A run of at least two consecutive chunks predicted as user speech (\texttt{nonidle\_k}) constitutes one false interruption. Each qualifying run is counted once, rather than counting its constituent chunks separately. For silence immediately following a reference \texttt{complete} label, activations within the first 3 chunks (\texttt{grace}) are excluded, as they belong to the turn-taking transition. IR is computed by dividing the total false interruption count by the duration of sustained silence hours. Lower values indicate greater robustness to false speech detections during user silence.
\end{itemize}

\noindent \textbf{Consist Speak:}

\begin{itemize}
    \item \textbf{Takeover Rate (TR):} We identify reference speech segments spanning at least 13 chunks (\texttt{nonidle\_l}) and evaluate predictions over each entire segment. Within a segment, brief pauses of up to two consecutive silent chunks do not split the segment; segmentation requires at least three consecutive silent chunks (\texttt{sil\_min}). A false takeover occurs when the model predicts either at least three consecutive silent chunks (\texttt{idle\_k}) or one \texttt{complete} chunk followed by at least two consecutive silent chunks. Each qualifying sequence is counted once. Silent sequences immediately preceded by an \texttt{incomplete} prediction are excluded, as they indicate continued waiting during a within-turn pause. TR is computed by dividing the total false takeover count by the duration of sustained speech. Lower values indicate greater robustness to premature system responses during sustained user speech.
\end{itemize}

\noindent \textbf{Pause Handling:}

\begin{itemize}
    \item \textbf{Takeover Rate (TR):} We identify within-turn pauses preceded by at least five consecutive reference \texttt{nonidle} chunks (\texttt{prefix\_nonidle}), with fewer than ten consecutive silent chunks (\texttt{sil\_max}). The evaluation window includes the final two speech chunks preceding the pause (\texttt{lookback}), the pause itself, comprising \texttt{incomplete} and associated silence, and the speech chunk immediately following the pause. Its duration therefore varies with the event rather than spanning a fixed number of chunks. Predictions outside this window are not attributed to the pause. A pause is classified as a false takeover only when both conditions hold: the model fails to emit \texttt{incomplete} or incorrectly emits \texttt{complete} at the pause, and its predictions contain at least three consecutive silent chunks within the evaluation window (\texttt{idle\_k}). Each affected pause is counted once. We report both the proportion of pause events with a false takeover and the number of affected pauses per hour of total audio. Lower values indicate more reliable waiting behavior during within-turn pauses.
\end{itemize}

\noindent \textbf{Turn Taking:}

\begin{itemize}
    \item \textbf{Takeover Rate:} We identify reference turn endings consisting of at least five preceding speech chunks (\texttt{prefix\_nonidle}), followed by \texttt{complete} and silence. The evaluation window begins at the reference \texttt{complete} anchor and spans five chunks (N). A successful takeover requires either one predicted \texttt{complete} chunk followed by at least two silent chunks, or at least three consecutive silent chunks without an explicit \texttt{complete} prediction (\texttt{idle\_k}). These confirmation rules also apply to latency calculation. TR is the proportion of reference turn endings with a confirmed takeover within the evaluation window. Higher values indicate more reliable turn-taking.

    \item \textbf{Latency:} We measure the interval from the reference \texttt{complete} anchor to the first confirmed takeover. The evaluation window extends by five additional chunks to 10 chunks (\texttt{delay\_n}), allowing delayed takeovers to contribute to the calculation. Only events with successful confirmation within this extended window are included. The delay is converted to time using the 160ms chunk duration. Lower values indicate faster response initiation.
    
    \item \textbf{False Complete:} We count predicted \texttt{complete} signals followed by silence confirmation that occur outside all valid turn-ending regions. Valid regions include the ten-chunk windows following reference \texttt{complete} anchors and turn-ending regions formed when a reference \texttt{incomplete} label is followed by at least six silent chunks (\texttt{pause\_upgrade}). Both region types are additionally extended backward by 2 chunks (\texttt{allow\_ahead}), so that \texttt{complete} predictions consistent with the look-ahead strategy are counted as valid rather than spurious. Each confirmed completion outside these regions contributes one false complete event. Lower values indicate fewer spurious utterance-completion detections.

    \end{itemize}

\noindent \textbf{User Backchannel:}

\begin{itemize}
    \item \textbf{Interruption Rate:} We evaluate predictions over each entire reference backchannel segment. A run of at least two consecutive chunks predicted as user speech (\texttt{nonidle\_k}) constitutes one false interruption, with each qualifying run counted once. We report both the proportion of backchannel events containing at least one false interruption and the false interruption count per hour, normalized by either total audio duration or total backchannel duration, as specified in the evaluation protocol. Lower values indicate greater robustness to unintended interruptions during user backchannels.
\end{itemize}

\noindent \textbf{User Interruption:}

\begin{itemize}
    \item \textbf{Interruption Rate:} We identify user speech onsets following reference silence and evaluate detection within the first five chunks after each onset (\(N\)). Detection requires at least two consecutive chunks predicted as user speech (\texttt{nonidle\_k}), with confirmation occurring at the end of the second chunk. This confirmation rule also applies to the latency and false interruption metrics below. IR is the proportion of reference interruption events successfully detected within the evaluation window. Higher values indicate more reliable interruption detection.

    \item \textbf{Latency:} We measure the interval from reference user speech onset to the end boundary of the second consecutive chunk predicted as user speech. Only events confirmed within an extended ten-chunk window (\texttt{delay\_n}), corresponding to 1.6 s after onset, contribute to this metric. Lower values indicate faster detection of user interruptions.

    \item \textbf{False Interruption:} We count predicted silence-to-speech transitions that satisfy the consecutive-chunk confirmation rule but occur outside all valid interruption intervals. Each valid interval spans ten chunks following a reference user speech onset. Each confirmed transition outside these intervals contributes one false interruption. Lower values indicate greater robustness to spurious interruption triggers.
\end{itemize}

\section{RoCS-Turn Training Configuration} \label{app:training_configuration}

We train RoCS-Turn using Qwen3-1.7B with low-rank adaptation (LoRA), while freezing the base LLM, audio encoder, and ASR model. Trainable parameters include the audio projector, LoRA adapters, and control-token embeddings and output parameters. LoRA is applied to the attention and feed-forward projections with rank 16, scaling factor 32, and dropout 0.05. Training runs for 15 epochs on 8 NVIDIA A100 GPUs using bfloat16 precision, a learning rate of $10^{-4}$, a warm-up ratio of 3\%, and no weight decay. A per-device batch size of two and 12 gradient accumulation steps yield an effective batch size of 192 instances. The maximum sequence length is 6,144 tokens.

Supervision is applied to the five control tokens at each chunk-level prediction position. To address class imbalance, we assign loss weights of 0.5, 1.0, 3.0, 3.0, and 2.5 to \texttt{idle}, \texttt{nonidle}, \texttt{backchannel}, \texttt{complete}, and \texttt{incomplete}, respectively. Selected data subsets additionally use rare-class oversampling with factors of 3.0, 2.0, and 1.5 for the latter three states, while retaining 75\% of silence-only instances. Training uses incremental transcripts produced by the same three-stream ASR procedure as deployment. Reference states are shifted by one chunk to support the 160ms look-ahead configuration.

We evaluate the model after each epoch on the left-out dev set, and select the checkpoint with the highest validation macro-F1 across \texttt{backchannel}, \texttt{complete}, and \texttt{incomplete}, computed at the chunk level without temporal tolerance. The complete training run, including validation, takes approximately 68.5 hours.

\section{RoCS-Turn Inference Control}

\subsection{Non-speech Gating}

During online inference, we apply a context-aware non-speech gate to the incremental ASR transcript before it enters the state prediction model. When the model predicts \texttt{idle} at previous step and the root-mean-square (RMS) energy over a 480ms sliding window falls below -40 decibels relative to full scale (dBFS), the current chunk's incremental transcript is set to an empty string. This suppresses spurious ASR text from near-silent inputs, such as quiet breathing and low-level background noise, while preserving textual updates during ongoing speech.

\subsection{State Machine} \label{app:rocs_state_machine}

RoCS-Turn employs a causal online state machine to convert raw chunk-level predictions into interaction decisions. The controller maintains flags indicating whether user speech has been detected, whether it is waiting for speech resumption, and whether the current user turn has ended. It also counts consecutive \texttt{idle} predictions during waiting. All state variables are reset at the beginning of each recording.

A \texttt{nonidle} prediction indicates user speech and clears the waiting counter and turn-completion flag. An \texttt{incomplete} prediction initiates or renews the waiting state if the turn has not already ended, resetting the waiting counter. During this state, \texttt{idle} predictions increment the counter: the first seven are passed through unchanged, whereas the eighth triggers an override to \texttt{complete}, permitting response initiation after 1.28 s without speech resumption. A \texttt{backchannel} prediction resets the counter while preserving the waiting state. A \texttt{complete} prediction marks turn completion and clears the speech-activity flag, waiting state, and counter. The controller registers the explicit completion action only once per turn; subsequent raw \texttt{complete} predictions remain in the output sequence but do not repeat this action. Other predictions are passed through unchanged.

For the variant with a resumption head, during an eligible waiting interval with a raw \texttt{idle} prediction, the controller outputs \texttt{incomplete} when the predicted probability of user speech resumption within 640ms is at least 0.7 and the additional-waiting budget remains available. Each such intervention consumes one chunk of the budget, which is capped at 16 chunks, corresponding to 2.56 s. Once the probability falls below the threshold or the budget is exhausted, the base waiting and timeout rules apply. Explicit \texttt{complete} predictions take precedence over this waiting policy and are not suppressed. The probability-guided policy operates within the waiting branch of the controller without modifying the backbone's state probabilities.

\section{Experiment Statistics}

\subsection{Full-Duplex-Bench-zh} \label{app:exp_full_duplex_zh}

Full-Duplex-Bench-zh, introduced in SoulX-Duplug~\cite{yan2026soulx}, evaluates pause handling, turn-taking, user backchannels, and user interruptions using the Full-Duplex-Bench evaluation framework. The turn-taking occurrence rate (TOR) measures whether the system initiates a response: lower values are desirable during within-turn pauses, whereas higher values are desirable after turn completion. Response latency (RL) measures the delay between the designated event boundary and response initiation. For backchannels, the response sustaining rate (RsR) measures whether the system maintains its response despite a user acknowledgment. Under the interruption v1 protocol, TOR measures response availability after the user interruption ends. The v1.5 protocol additionally requires the system to stop its ongoing response and subsequently respond to the user; the responding rate (RpR) measures the proportion of such successful behaviors, while stop latency (SL) and RL measure the delays in stopping and resuming a response, respectively. Overall accuracy (ACC) averages \(1-\mathrm{TOR}_{\mathrm{pause}}\), turn-taking TOR, RsR, interruption v1 TOR, and RpR. Overall latency averages the four corresponding latency measures when all are available.

Because RoCS-Turn predicts interaction states without generating speech, we reconstruct system speaking intervals from its chunk-level decisions and apply behavior-based proxies for the benchmark metrics. The same procedure is used for Easy-Turn, smart-turn-v3.2, and Lychee-FD. For Freeze-Omni~\cite{wang2024freeze}, SoulX-Duplug, and X2-Turn, we use publicly reported latencies measured from generated speech, which include interaction decisions, speech generation, and output scheduling. Their reported latencies measure controller decisions on the 160ms chunk grid, excluding speech generation, playback scheduling, inference runtime, and RoCS-Turn's additional look-ahead delay. This protocol isolates interaction timing from hardware and speech-generation overhead. In contrast, results marked with an asterisk are taken from public reports and measure latency from generated speech. These two latency definitions are therefore not directly comparable; latency comparisons are restricted to systems evaluated under the same protocol. Behavioral scores also reflect different assessment procedures and should be interpreted with this distinction in mind.

As shown in Table~\ref{tab:full_duplex_bench_zh}, RoCS-Turn achieves an overall ACC of 0.990, with perfect scores for turn-taking TOR, backchannel RsR, and interruption v1 TOR. Its interruption v1.5 RpR reaches 0.988, and its pause TOR is 0.038. Among systems evaluated using the decision-based proxy, RoCS-Turn achieves stronger behavioral accuracy than Easy-Turn and smart-turn-v3.2, with a higher overall decision latency of 0.154 s compared with 0.108 s and 0.144 s, respectively.

Lychee-FD's missing latency entries require separate interpretation. Under the v1 protocol, ongoing speech or premature vocalizations can satisfy the response-occurrence criterion and produce zero latency after negative delays are clipped. Such values do not represent valid, prompt responses, so we omit them. Under v1.5, Lychee-FD produces no qualifying stop-and-respond events, yielding an RpR of 0 and leaving SL and RL undefined. Its overall latency is consequently also omitted.

\begin{table*}[htp]
\centering
\resizebox{1\textwidth}{!}{
\begin{tabular}{cccccccccccccccccccccc}
\toprule

 \multirow{2}{*}{\textbf{Model}} & \multicolumn{1}{c}{\textbf{Pause}} & \multicolumn{2}{c}{\textbf{Turn-Taking}} & \multicolumn{1}{c}{\textbf{Backchannel}} & \multicolumn{2}{c}{\textbf{Interruption v1}} & \multicolumn{3}{c}{\textbf{Interruption v1.5}} & \multicolumn{2}{c}{\textbf{Overall}}  \\  \cmidrule(lr){2-2}  \cmidrule(lr){3-4} \cmidrule(lr){5-5} \cmidrule(lr){6-7} \cmidrule(lr){8-10} \cmidrule(lr){11-12} 

 & TOR$\downarrow$ & TOR$\uparrow$ & RL$\downarrow$ & RsR$\uparrow$ & TOR$\uparrow$ & RL (s) $\downarrow$ & RpR$\uparrow$ & SL (s) $\downarrow$ & RL (s) $\downarrow$ & ACC$\uparrow$ & Latency (s) $\downarrow$  \\ \midrule
Freeze-Omni* & 0.042 & 0.652 & 0.780 & 0.700 & 0.975 & \textbf{0.232} & 0.440 & 1.300 & 1.630 & 0.745 & 0.986 \\
SoulX-Duplug* & 0.038 & 0.994 & \textbf{0.767} & 0.800 & 0.994 & 1.089 & 0.830 & 0.380 & 1.150 & 0.916 & \textbf{0.847}  \\
X2-Turn* & 0.033 & 0.994 & 0.888 & 0.980 & 1.000 & 1.165 & 0.932 & 0.578 & \textbf{0.979} & 0.975 & 0.903 \\ \hline
Easy-Turn & 0.063 & \textbf{1.000} & \textbf{0.011} & 0.985 & 0.981 & \textbf{0.026} & 0.969 & 0.367 & \textbf{0.027} & 0.974 & \textbf{0.108} \\
smart-turn-v3.2 & 0.067 & 0.955 & 0.045 & 0.960 & 0.988 & 0.084 & 0.913 & 0.368 & 0.079 & 0.950 & 0.144 \\
Lychee-FD & \textbf{0.029} & 0.761 & --- & 0.673 & 0.578 &  ---  & 0.000 & --- & --- & 0.597 & --- \\ \hline
RoCS-Turn & 0.038 & \textbf{1.000} & 0.024 & \textbf{1.000} & \textbf{1.000} & 0.093 & \textbf{0.988} & 0.406 & 0.094 & \textbf{0.990} & 0.154 \\
\bottomrule
\end{tabular}
}
\caption{Model performance on Full-Duplex-Bench-zh. Best performance is highlighted in \textbf{bold}. * Statistics for these models are derived from public reports, with latency measured from actual generated speech.}
\label{tab:full_duplex_bench_zh}
\end{table*}

\subsection{SmoothConv\_test}

\begin{table*}[h]
\centering
\resizebox{1\textwidth}{!}{
\begin{tabular}{cccccccccccccccccccccc}
\toprule
 \multirow{2}{*}{\textbf{Model}} & \multicolumn{1}{c}{\textbf{Consist Idle}} & \multicolumn{1}{c}{\textbf{Consist Speak}} & \multicolumn{1}{c}{\textbf{Pause Handling}} & \multicolumn{3}{c}{\textbf{Turn Taking}} & \multicolumn{1}{c}{\textbf{Backchannel}} & \multicolumn{3}{c}{\textbf{User Interruption}}  \\  \cmidrule(lr){2-2}  \cmidrule(lr){3-3} \cmidrule(lr){4-4} \cmidrule(lr){5-7} \cmidrule(lr){8-8} \cmidrule(lr){9-11} 
 & IR (/h) $\downarrow$ & TR (/h) $\downarrow$ & TR (\%) $\downarrow$ & TR (\%) $\uparrow$  & Latency (ms) $\downarrow$ & FC (/h) $\downarrow$  & IR (\%) $\downarrow$  & IR (\%) $\uparrow$ & Latency (ms) $\downarrow$ & FI (/h) $\downarrow$  \\ \midrule
  Easy-Turn & 155.7 & 28.14 & 15.4 & 92.4 & 516 & 53.3 & 35.2 & \textbf{91.3} & 331 & 119.0 \\
  smart-turn-v3.2 & 155.7 & 25.97 & \textbf{15.2} & 88.8 & 578 & 95.1 & 35.2 & \textbf{91.3} & 331 & 115.8 \\
  SoulX-Duplug &  56.8 & 517.32 & 65.5 & \textbf{98.1} & 494 & 166.8 & 18.5 & 87.4 & 350 & 157.8 \\
  X2-Turn & 122.3 & 989.18 & 79.9 & 97.6 & 486 & 93.4 & \textbf{4.7} & 31.0 & 375 & 81.9 \\
  Lychee-FD & 155.7 & 21.65 & 27.6 & 82.7 & 634 & \textbf{9.9} & 35.2 & \textbf{91.3} & 331 & 143.7  \\ \hline
  RoCS-Turn & \textbf{40.7}  & \textbf{19.48} & 26.6 & 97.2 & 494 & 52.7 & 11.3 & 88.8 & 331 & 27.7 \\
  + Resumption Head & \textbf{40.7} & \textbf{19.48} & 21.3 & 97.2 & 494 & 52.7 & 11.3 & 88.8 & 331 & \textbf{23.8}  \\
\bottomrule
\end{tabular}
}
\caption{Model performance on SmoothConv\_test evaluation set. Best performance is highlighted in \textbf{bold}.}
\label{tab:SmoothConv_exp}
\end{table*}

SmoothConv contains spontaneous Mandarin conversations in tutoring and social-chat settings, with expert annotations covering overlapping speech, backchannels, pauses, and turn transitions. Its extended conversational recordings support evaluation of multiple interaction events within continuous contexts. We evaluate its held-out test set after revising the labels using our annotation pipeline. As shown in Table~\ref{tab:SmoothConv_exp}, RoCS-Turn achieves the lowest false interruption rate during sustained silence (40.7/h) and false takeover rate during sustained speech (19.48/h), while maintaining a high turn-taking rate of 97.2\% with 494ms latency. The resumption head reduces pause-handling errors from 26.6\% to 21.3\%, a relative reduction of 19.9\%, without changing turn-taking rate or latency. It also lowers the false interruption rate from 27.7/h to 23.8/h. RoCS-Turn incorrectly interrupts 11.3\% of backchannels while detecting 88.8\% of genuine user interruptions. Although X2-Turn achieves fewer backchannel interruptions, its user-interruption detection rate is only 31.0\%. RoCS-Turn's false complete rate is 52.7/h, lower than all baselines except Lychee-FD at 9.9/h. However, its pause-handling error rate remains above those of Easy-Turn and smart-turn-v3.2, indicating room for improvement in distinguishing temporary pauses from turn endings.

\subsection{DuplexConv\_test}

\begin{table*}[h]
\centering
\resizebox{1\textwidth}{!}{
\begin{tabular}{cccccccccccccccccccccc}
\toprule
 \multirow{2}{*}{\textbf{Model}} & \multicolumn{1}{c}{\textbf{Consist Idle}} & \multicolumn{1}{c}{\textbf{Consist Speak}} & \multicolumn{1}{c}{\textbf{Pause Handling}} & \multicolumn{3}{c}{\textbf{Turn Taking}} & \multicolumn{1}{c}{\textbf{Backchannel}} & \multicolumn{3}{c}{\textbf{User Interruption}}  \\  \cmidrule(lr){2-2}  \cmidrule(lr){3-3} \cmidrule(lr){4-4} \cmidrule(lr){5-7} \cmidrule(lr){8-8} \cmidrule(lr){9-11} 
 & IR (/h) $\downarrow$ & TR (/h) $\downarrow$ & TR (\%) $\downarrow$ & TR (\%) $\uparrow$  & Latency (ms) $\downarrow$ & FC (/h) $\downarrow$  & IR (\%) $\downarrow$  & IR (\%) $\uparrow$ & Latency (ms) $\downarrow$ & FI (/h) $\downarrow$  \\ \midrule
  Easy-Turn & 69.9 & 19.70 & 15.9 & 92.6 & 554 &  48.3 & 52.6 & \textbf{93.2} & 341 & 115.6 \\
  smart-turn-v3.2 & 69.9 & 21.49 & \textbf{13.5} & 83.1 & 654 & 88.2 & 52.6 & \textbf{93.2} & 341 & 112.3 \\
  SoulX-Duplug &  31.4 & 398.09 & 67.0 & \textbf{98.3} & 528 & 138.5 & 14.0 & 86.6 & 401 & 144.8 \\ 
  X2-Turn &  45.0 & 792.00 & 83.6 & 98.2 & 485 & 68.5 & \textbf{1.2} & 41.6 & 379 & 63.4 \\
  Lychee-FD & 69.9 & 20.29 & 28.1 & 70.7 & 686 & \textbf{12.0} & 52.6 & \textbf{93.2} & 341 & 140.2 \\ \hline
  RoCS-Turn  & \textbf{10.9}  & \textbf{13.73} & 20.2 & 96.7 & 508 & 53.2  & 7.2  & 91.2 & 344 & 20.4  \\
  + Resumption Head & \textbf{10.9} & \textbf{13.73} & 19.0 & 96.5 & 508 & 53.3 & 7.2 & 91.2 & 344 & \textbf{17.6}  \\
\bottomrule
\end{tabular}
}
\caption{Model performance on DuplexConv\_test evaluation set. Best performance is highlighted in \textbf{bold}.}
\label{tab:DuplexConv_exp}
\end{table*}

DuplexConv comprises natural Mandarin conversations in tutoring and social-chat settings, sharing its conversational sources with SmoothConv but using LLM-assisted annotations for larger-scale data construction. We evaluate its held-out test set after revising the interaction labels using our annotation pipeline. Table~\ref{tab:DuplexConv_exp} shows that RoCS-Turn achieves the lowest false interruption rate during sustained silence (10.9/h) and false takeover rate during sustained speech (13.73/h). It maintains a turn-taking rate of 96.7\% with 508ms latency, while incorrectly interrupting 7.2\% of backchannels and detecting 91.2\% of genuine user interruptions. X2-Turn achieves fewer backchannel interruptions (1.2\%) but detects only 41.6\% of user interruptions, illustrating the importance of assessing both behaviors jointly. The resumption head reduces pause-handling errors from 20.2\% to 19.0\% and the false interruption rate from 20.4/h to 17.6/h, with a 0.2\% decrease in turn-taking rate and unchanged latency. RoCS-Turn records a false complete rate of 53.2/h, below smart-turn-v3.2, SoulX-Duplug, and X2-Turn, but above Easy-Turn (48.3/h) and Lychee-FD (12.0/h). Pause handling also remains weaker than Easy-Turn and smart-turn-v3.2, leaving room for improvement despite its strong sustained-state robustness and interruption detection.

\subsection{Dialogue\_syn}

\begin{table*}[h]
\centering
\resizebox{1\textwidth}{!}{
\begin{tabular}{cccccccccccccccccccccc}
\toprule
 \multirow{2}{*}{\textbf{Model}} & \multicolumn{1}{c}{\textbf{Consist Idle}} & \multicolumn{1}{c}{\textbf{Consist Speak}} & \multicolumn{1}{c}{\textbf{Pause Handling}} & \multicolumn{3}{c}{\textbf{Turn Taking}} & \multicolumn{1}{c}{\textbf{Backchannel}} & \multicolumn{3}{c}{\textbf{User Interruption}}  \\  \cmidrule(lr){2-2}  \cmidrule(lr){3-3} \cmidrule(lr){4-4} \cmidrule(lr){5-7} \cmidrule(lr){8-8} \cmidrule(lr){9-11} 
 & IR (/h) $\downarrow$ & TR (/h) $\downarrow$ & TR (\%) $\downarrow$ & TR (\%) $\uparrow$  & Latency (ms) $\downarrow$ & FC (/h) $\downarrow$  & IR (\%) $\downarrow$  & IR (\%) $\uparrow$ & Latency (ms) $\downarrow$ & FI (/h) $\downarrow$  \\ \midrule
  Easy-Turn & 233.3 & 7.15 & \textbf{9.5} & 89.5 & 554 & 89.4 & 38.0 & \textbf{96.2} & 328 & 153.1 \\
  smart-turn-v3.2 & 233.4 & 7.64 & 10.3 & 87.8 & 589 & 156.4  & 38.0 & \textbf{96.2} & 328 & 150.8 \\
  SoulX-Duplug & 142.6 & 476.91 & 63.9 & 96.7 & 502 & 242.8 & 26.8 & 85.4 & 351 & 246.8 \\
  X2-Turn & 198.7 & 740.88 & 62.9 & 99.7 & 481 & 202.6 & \textbf{2.1} & 74.2 & 364 & 130.7  \\
  Lychee-FD & 233.3 & 6.90 & 18.6 & 75.6 & 678 & \textbf{11.7} & 38.0 & \textbf{96.2} & 328 & 193.4 \\ \hline
  RoCS-Turn & \textbf{15.9}  & \textbf{1.48}  & 17.2 & \textbf{99.8} & 482 & 28.6 & 5.7  & 94.8 & 323 & 14.9  \\
  + Resumption Head & \textbf{15.9} & \textbf{1.48} & 12.9 & \textbf{99.8} & 484 & 28.8 & 5.7 & 94.8 & 323 & \textbf{8.2}  \\
\bottomrule
\end{tabular}
}
\caption{Model performance on synthesized dialogue evaluation set. Best performance is highlighted in \textbf{bold}.}
\label{tab:Dialogue_syn_exp}
\end{table*}

Dialogue\_syn is a synthetic dialogue benchmark constructed from authentic transcripts using our controllable synthesis pipeline. It combines synthesized user speech with inserted within-turn pauses, contextually appropriate backchannels, and simulated assistant-response intervals. Recorded background noise provides additional acoustic variation. The resulting continuous user-side streams enable evaluation of multiple interaction events with controlled temporal annotations. Table~\ref{tab:Dialogue_syn_exp} shows that RoCS-Turn achieves the lowest false interruption rate during sustained silence (15.9/h) and false takeover rate during sustained speech (1.48/h). It also achieves the highest turn-taking rate of 99.8\% with 482ms latency, closely matching the fastest baseline. For backchannels and user interruptions, RoCS-Turn combines a low erroneous interruption proportion of 5.7\% with a detection rate of 94.8\%, while achieving a false interruption rate of 14.9/h, substantially below all baselines. The resumption head reduces pause-handling errors from 17.2\% to 12.9\% and the false interruption rate from 14.9/h to 8.2/h, corresponding to relative reductions of 25.0\% and 45.0\%, respectively. These gains preserve the turn-taking rate while increasing takeover latency by only 2ms. RoCS-Turn also achieves a false complete rate of 28.6/h, lower than all baselines except Lychee-FD at 11.7/h. Nevertheless, Easy-Turn and smart-turn-v3.2 achieve fewer pause-handling errors. These controlled synthetic results complement the evaluation on spontaneous recordings.

\subsection{Dialogue\_noise}

\begin{table*}[h]
\centering
\resizebox{1\textwidth}{!}{
\begin{tabular}{cccccccccccccccccccccc}
\toprule
 \multirow{2}{*}{\textbf{Model}} & \multicolumn{1}{c}{\textbf{Consist Idle}} & \multicolumn{1}{c}{\textbf{Consist Speak}} & \multicolumn{1}{c}{\textbf{Pause Handling}} & \multicolumn{3}{c}{\textbf{Turn Taking}} & \multicolumn{1}{c}{\textbf{Backchannel}} & \multicolumn{3}{c}{\textbf{User Interruption}}  \\  \cmidrule(lr){2-2}  \cmidrule(lr){3-3} \cmidrule(lr){4-4} \cmidrule(lr){5-7} \cmidrule(lr){8-8} \cmidrule(lr){9-11} 
 & IR (/h) $\downarrow$ & TR (/h) $\downarrow$ & TR (\%) $\downarrow$ & TR (\%) $\uparrow$  & Latency (ms) $\downarrow$ & FC (/h) $\downarrow$  & IR (\%) $\downarrow$  & IR (\%) $\uparrow$ & Latency (ms) $\downarrow$ & FI (/h) $\downarrow$  \\ \midrule
  Easy-Turn & 763.9 & 105.08 & \textbf{16.8} & 85.4 & 516 & 115.9 & 100.0 & 92.0 & 328 & 121.8 \\
  smart-turn-v3.2 & 763.9 & 108.18 & 20.0 & 85.3 & 524 & 135.9 & 100.0 & 92.0 & 328 & 124.3 \\
  SoulX-Duplug & 288.1 & 829.01 & 64.3 & 87.6 & 539 & 335.8 & \textbf{0.0} & 84.2 & 384 & 452.3 \\
  X2-Turn & 688.8 & 1074.69 & 71.9 & 96.6 & 490 & 345.4 & \textbf{0.0} & 58.9 & 380 & 292.9 \\
  Lychee-FD & 763.9 & 77.14 & 20.2 & 77.4 & 605 & \textbf{1.3} & 100.0 & 92.0 & 328 & 151.9  \\ \hline
  RoCS-Turn & \textbf{181.7} & 33.24 & 22.3 & \textbf{98.7} & 494 & 34.2  & 50.0 & \textbf{92.6} & 330 & 21.6  \\
  + Resumption Head &  \textbf{181.7} & \textbf{32.55} & 19.7 & 98.5 & 494 & 34.3 & 50.0 & \textbf{92.6} & 330 & \textbf{15.7}  \\
\bottomrule
\end{tabular}
}
\caption{Model performance on synthesized dialogue evaluation set with background noise. Best performance is highlighted in \textbf{bold}. }
\label{tab:Dialogue_noise_exp}
\end{table*}

Dialogue\_noise evaluates interaction-state prediction under background noise and interfering speech. The synthesis pipeline incorporates variable speech overlap, simulated room acoustics, and recorded environmental noise, with SIRs of 3–5dB and SNRs of 5–12.5dB. These conditions challenge models to distinguish target-user activity from unrelated speech and acoustic interference.

Table~\ref{tab:Dialogue_noise_exp} reveals substantial robustness limitations among existing models. False interruption rates during sustained user silence range from 288.1/h to 763.9/h, while false takeover rates during sustained speech range from 77.14/h to 1074.69/h. Compared with Dialogue\_syn, all baselines exhibit higher error frequencies on both measures, consistent with increased sensitivity to acoustic interference. RoCS-Turn achieves rates of 181.7/h and 33.24/h, respectively, outperforming all baselines, although its errors also increase under these challenging conditions. It maintains the highest turn-taking rate of 98.7\% with 494ms latency and the highest user-interruption detection rate of 92.6\%. Its false interruption rate is only 21.6/h, compared with at least 121.8/h among the baselines.

The resumption head further reduces pause-handling errors from 22.3\% to 19.7\% and the false interruption rate from 21.6/h to 15.7/h, with only a 0.2\% decrease in turn-taking rate and unchanged latency. It also lowers false takeovers during sustained speech to 32.55/h. RoCS-Turn achieves a false complete rate of 34.2/h, lower than all baselines except Lychee-FD at 1.3/h. Nevertheless, Easy-Turn remains stronger in pause handling. Backchannel results are based on only two events and are therefore excluded from the aggregate Backchannel metric. These results demonstrate RoCS-Turn's stronger robustness to interference while highlighting remaining difficulties in pause interpretation and turn-completion detection.

\subsection{Medical}

\begin{table*}[h]
\centering
\resizebox{1\textwidth}{!}{
\begin{tabular}{cccccccccccccccccccccc}
\toprule
 \multirow{2}{*}{\textbf{Model}} & \multicolumn{1}{c}{\textbf{Consist Idle}} & \multicolumn{1}{c}{\textbf{Consist Speak}} & \multicolumn{1}{c}{\textbf{Pause Handling}} & \multicolumn{3}{c}{\textbf{Turn Taking}} & \multicolumn{1}{c}{\textbf{Backchannel}} & \multicolumn{3}{c}{\textbf{User Interruption}}  \\  \cmidrule(lr){2-2}  \cmidrule(lr){3-3} \cmidrule(lr){4-4} \cmidrule(lr){5-7} \cmidrule(lr){8-8} \cmidrule(lr){9-11} 
 & IR (/h) $\downarrow$ & TR (/h) $\downarrow$ & TR (\%) $\downarrow$ & TR (\%) $\uparrow$  & Latency (ms) $\downarrow$ & FC (/h) $\downarrow$  & IR (\%) $\downarrow$  & IR (\%) $\uparrow$ & Latency (ms) $\downarrow$ & FI (/h) $\downarrow$  \\ \midrule
  Easy-Turn & 27.6 & 22.20 & 22.8 & 94.4 & 498 & 39.0 & 36.8 & \textbf{92.4} & 330 & 23.2 \\
  smart-turn-v3.2 & 27.6 & 20.23 & 20.7 & 92.9 & 526 & 50.0 & 36.8 & \textbf{92.4} & 330 & 23.1 \\
  SoulX-Duplug & \textbf{8.4} & 663.74 & 79.2 & \textbf{97.3} & 490 & 95.6 & 19.1 & 85.9 & 362 & 65.5  \\
  X2-Turn & 68.4 & 970.01 & 82.6 & 96.1 & 488 & 71.4 & \textbf{12.8} & 52.7 & 395 & 81.7 \\
  Lychee-FD & 27.6 & 22.20 & 34.0 & 85.2 & 598 & \textbf{15.2} & 36.8 & \textbf{92.4} & 330 & 35.3 \\ \hline
  RoCS-Turn & 10.9  & \textbf{5.55}  & 34.0 & 95.7 & 496 & 18.7  & 13.3 & 92.0 & 326 & 11.2  \\
  + Resumption Head & 10.9 & \textbf{5.37} & \textbf{17.0} & 94.2 & 498 & 18.9 & 13.3 & 92.0 & 326 & \textbf{7.3} \\
\bottomrule
\end{tabular}
}
\caption{Performance on real-world medical consultation dialogues. Best performance is highlighted in \textbf{bold}.}
\label{tab:medical_exp}
\end{table*}

The Medical test set comprises real user conversations with a healthcare voice assistant, retaining only user-side audio. These spontaneous consultations capture varied speaking habits and pauses as users formulate their descriptions, providing a realistic setting for evaluating response timing and interruption handling. Table~\ref{tab:medical_exp} shows that RoCS-Turn achieves substantially fewer false takeovers during sustained speech (5.55/h) than the strongest baseline (20.23/h), while maintaining a turn-taking rate of 95.7\% with 496ms latency. Its false interruption rate during sustained silence is 10.9/h, compared with SoulX-Duplug's 8.4/h. RoCS-Turn also combines a low backchannel interruption proportion of 13.3\% with a user-interruption detection rate of 92.0\%, avoiding the markedly lower detection rate observed for X2-Turn. The resumption head is particularly effective on this test set: it halves pause-handling errors from 34.0\% to 17.0\%, outperforming all baselines, and reduces the false interruption rate from 11.2/h to 7.3/h. These improvements incur a 1.5\% decrease in turn-taking rate and a 2ms increase in latency. RoCS-Turn achieves a false complete rate of 18.7/h, lower than all baselines except Lychee-FD at 15.2/h; adding the resumption head slightly increases this rate to 18.9/h. The results support the value of adaptive waiting in spontaneous medical consultations.

\subsection{Voice\_Assistant}

\begin{table*}[h]
\centering
\resizebox{1\textwidth}{!}{
\begin{tabular}{cccccccccccccccccccccc}
\toprule
 \multirow{2}{*}{\textbf{Model}} & \multicolumn{1}{c}{\textbf{Consist Idle}} & \multicolumn{1}{c}{\textbf{Consist Speak}} & \multicolumn{1}{c}{\textbf{Pause Handling}} & \multicolumn{3}{c}{\textbf{Turn Taking}} & \multicolumn{1}{c}{\textbf{Backchannel}} & \multicolumn{3}{c}{\textbf{User Interruption}}  \\  \cmidrule(lr){2-2}  \cmidrule(lr){3-3} \cmidrule(lr){4-4} \cmidrule(lr){5-7} \cmidrule(lr){8-8} \cmidrule(lr){9-11} 
 & IR (/h) $\downarrow$ & TR (/h) $\downarrow$ & TR (\%) $\downarrow$ & TR (\%) $\uparrow$  & Latency (ms) $\downarrow$ & FC (/h) $\downarrow$  & IR (\%) $\downarrow$  & IR (\%) $\uparrow$ & Latency (ms) $\downarrow$ & FI (/h) $\downarrow$  \\ \midrule
  Easy-Turn & 87.7 & 28.87 & 11.4 & 95.7 & 492 & 27.2 & 26.2 & \textbf{94.2} & 328 & 30.2 \\
  smart-turn-v3.2 & 87.7 & 26.14 & \textbf{11.2} & 91.3 & 564 & 43.4 & 26.2 & \textbf{94.2} & 328 & 29.3 \\
  SoulX-Duplug & 28.3 & 633.58 & 74.0 & \textbf{98.1} & 488 & 111.5 & 11.2 & 87.5 & 359 & 56.9 \\
  X2-Turn & 127.7 & 788.86 & 71.2 & 96.4 & 486 & 68.8 & \textbf{8.9} & 44.3 & 380 & 110.1 \\
  Lychee-FD & 87.7 & 25.36 & 23.4 & 82.3 & 622 & \textbf{16.4} & 26.2 & \textbf{94.2} & 328 & 41.4 \\ \hline
  RoCS-Turn & \textbf{21.8}  & \textbf{12.49} & 19.7 & 96.9 & 486 & 21.3 & 9.5  & 93.6 & 325 & 14.0  \\
  + Resumption Head &  \textbf{21.8} & 12.88 & 12.6 & 96.4 & 486 & 21.4 & 9.5 & 93.6 & 325 & \textbf{10.6}  \\
\bottomrule
\end{tabular}
}
\caption{Performance on real-world interactions with a voice assistant. Best performance is highlighted in \textbf{bold}.}
\label{tab:voice_assistant_exp}
\end{table*}

The Voice\_Assistant test set comprises spontaneous interactions between real users and a general-purpose voice assistant, retaining only user-side audio. It captures diverse expressions, speaking habits, and conversational timing, enabling evaluation under realistic usage conditions.

Table~\ref{tab:voice_assistant_exp} shows that RoCS-Turn achieves the lowest false interruption rate during sustained silence (21.8/h) and false takeover rate during sustained speech (12.49/h). It maintains a turn-taking rate of 96.9\% with 486ms latency, matching the fastest baseline. RoCS-Turn also combines a low backchannel interruption proportion of 9.5\% with a user-interruption detection rate of 93.6\% and 325ms latency. Its false interruption rate is 14.0/h, compared with at least 29.3/h among the baselines. The resumption head reduces pause-handling errors from 19.7\% to 12.6\%, a relative reduction of 36.0\%, and lowers the false interruption rate from 14.0/h to 10.6/h. These gains incur a 0.5\% decrease in turn-taking rate without increasing latency, although false takeovers during sustained speech rise slightly to 12.88/h. Pause handling remains weaker than Easy-Turn and smart-turn-v3.2. RoCS-Turn achieves a false complete rate of 21.3/h, lower than all baselines except Lychee-FD at 16.4/h; adding the resumption head slightly increases this rate to 21.4/h. RoCS-Turn therefore combines reliable response initiation and interruption detection with fewer disruptive errors in real user interactions.

\section{Waiting Policy with Resumption Probability}

\subsection{Development-Set Validation}

We additionally evaluate the waiting-policy configuration on a held-out development set comprising 1,000 audio windows and 22.0 hours of recordings, disjoint from the test sets. The resumption head provides, at each update $t$, the probability $q_{t,j}$ that the user will resume speaking within a future horizon $H_j$, where $(H_1,H_2,H_3)=(320,640,1280)$ ms. During eligible waiting intervals following an \texttt{incomplete} prediction, the controller outputs \texttt{incomplete} in place of a raw \texttt{idle} prediction when $q_{t,j}\geq\theta$, subject to an additional-waiting budget of $C=16$ chunks (2.56s). Lower thresholds increase the frequency of waiting interventions, while longer horizons account for speech resumption farther into the future. We sweep the probability threshold $\theta \in [0.1,0.9]$ across prediction horizons of 320, 640, and 1280ms. 

\begin{figure*}[h]
  \centering
  \includegraphics[width=1\textwidth]{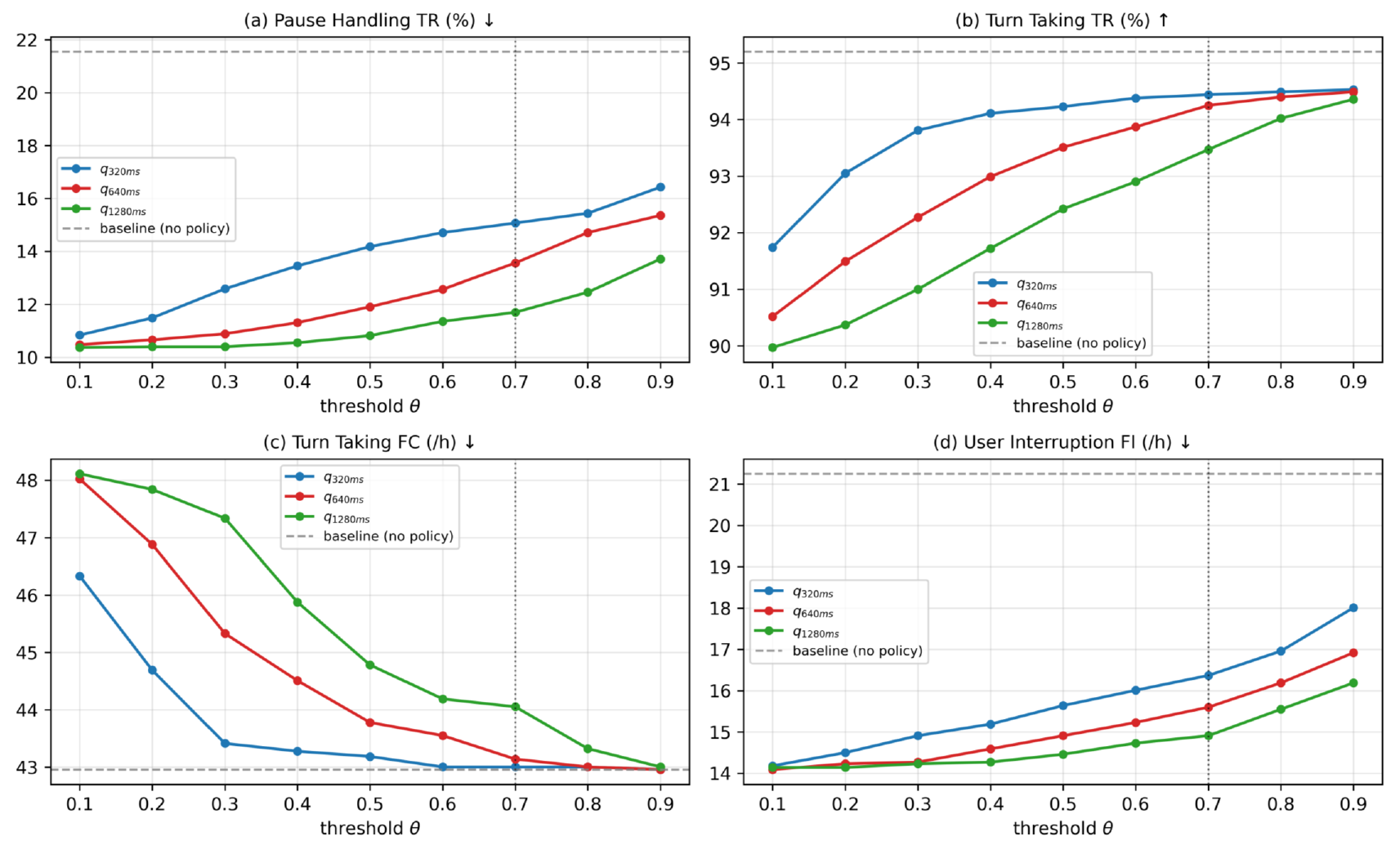}
  \caption{Waiting-policy sensitivity to the probability threshold $\theta$ and prediction horizon on a held-out development set. Dashed lines indicate the no-policy baseline, and vertical dotted lines mark $\theta=0.7$.}
  \label{fig:resumption_time_theta_dev}
\end{figure*}

Figure~\ref{fig:resumption_time_theta_dev} shows that lower thresholds generally reduce premature takeovers during pauses but also decrease successful turn-taking within the evaluation window. Longer horizons provide stronger pause protection, accompanied by larger turn-taking losses. At the adopted configuration of 640ms and $\theta=0.7$, Pause Handling TR is 13.6\%, while Turn Taking TR reaches 94.3\%. At the same threshold, the 320ms horizon yields weaker pause protection (15.1\%) with a similar turn-taking rate (94.4\%), whereas the 1280ms horizon reduces pause errors to 11.7\% but lowers turn-taking rate to 93.5\%. For the 640ms horizon, increasing $\theta$ from 0.7 to 0.9 improves Turn Taking TR by only approximately 0.2\%, while Pause Handling TR rises from 13.6\% to 15.4\%. At $\theta=0.7$, the false complete rate remains close to the no-policy baseline, and the false interruption rate decreases to 15.6/h. These development-set results support the adopted configuration as a practical balance between pause protection and timely takeover. This additional validation corroborates the configuration.

\subsection{Waiting Horizon Sensitivity}

\begin{figure*}[h]
  \centering
  \includegraphics[width=0.88\textwidth]{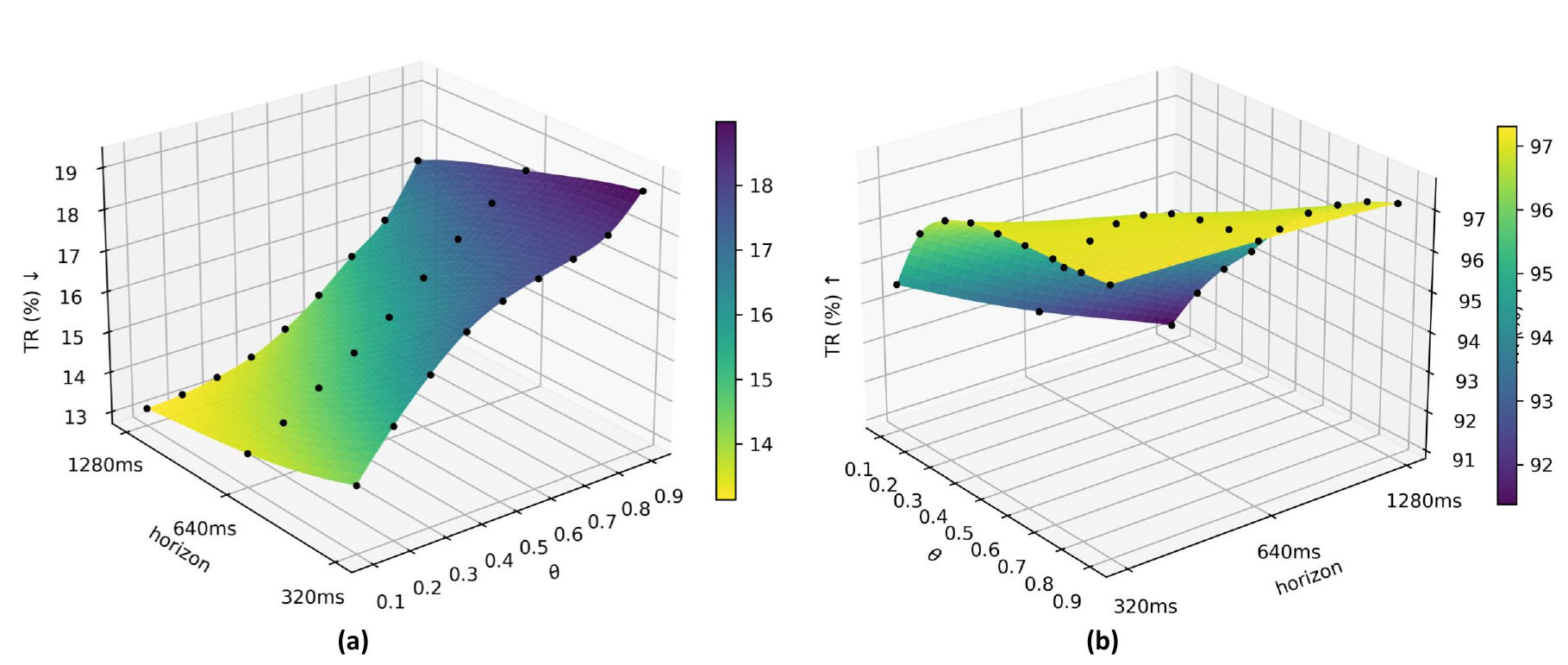}
  \caption{Waiting-horizon sensitivity across probability thresholds. (a) Pause Handling TR; (b) Turn Taking TR. Results are arithmetic means over six evaluation sets.}
  \label{fig:resumption_time_theta}
\end{figure*}

These test-set sweeps are reported only as post-hoc sensitivity analyses and are not used for model or policy selection. We analyze horizon sensitivity through offline policy simulation and report Pause Handling TR and Turn Taking TR averaged over the six evaluation sets in Fig.~\ref{fig:resumption_time_theta}. Longer horizons and lower thresholds generally provide stronger pause protection at the cost of fewer timely takeovers. For example, the 1280ms horizon with $\theta=0.1$ reduces Pause Handling TR from the no-policy baseline of 23.3\% to 13.1\%, but also reduces Turn Taking TR from 97.5\% to 91.2\%. Conversely, the 320ms horizon with $\theta=0.9$ preserves a Turn Taking TR of 97.3\% while providing weaker pause protection.

The adopted 640ms horizon with $\theta=0.7$ reduces Pause Handling TR to 17.1\%, a relative reduction of 26.6\%, while maintaining Turn Taking TR at 97.1\%, only 0.4\% below the baseline. 

\subsection{Policy Threshold Sensitivity}

\begin{figure*}[h]
  \centering
  \includegraphics[width=0.9\textwidth]{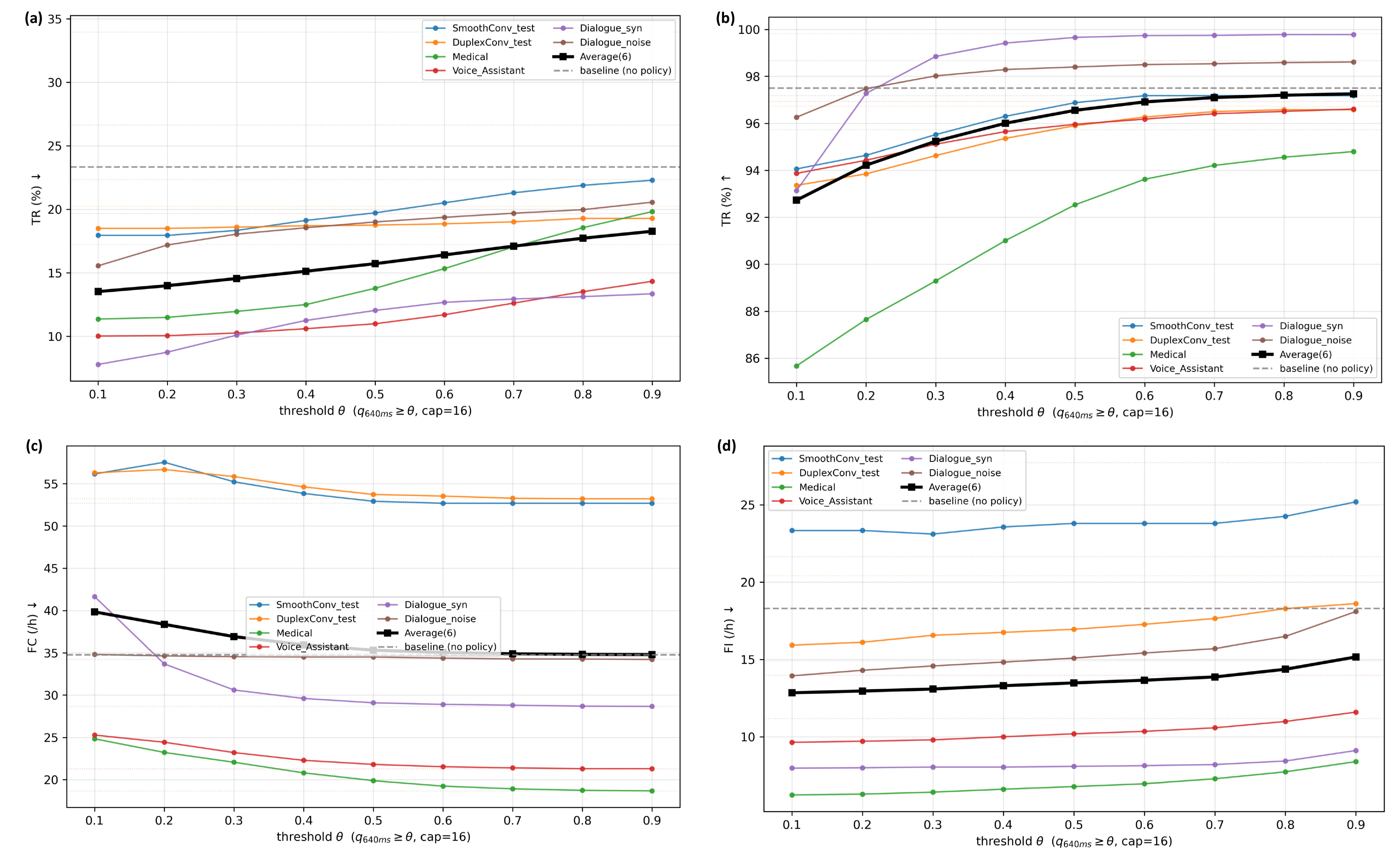}
  \caption{Policy-threshold sensitivity with a fixed 640ms prediction horizon. (a) Pause Handling TR; (b) Turn Taking TR; (c) Turn Taking FC; (d) User Interruption FI. Results are arithmetic means over six evaluation sets.}
  \label{fig:resumption_theta}
\end{figure*}

With the horizon fixed at 640ms, we analyze $\theta \in [0.1,0.9]$ using four event-level metrics averaged over the six evaluation sets, as shown in Fig.~\ref{fig:resumption_theta}. Lowering the threshold strengthens pause protection but reduces timely turn-taking. At $\theta=0.1$, Pause Handling TR decreases from 23.3\% to 13.5\%, while Turn Taking TR decreases from 97.5\% to 92.7\%.

Turn Taking TR exhibits diminishing recovery as the threshold increases, reaching 97.1\% at $\theta=0.7$ and changing little thereafter. Meanwhile, higher thresholds continue to weaken pause protection. The false complete rate varies by no more than approximately 2.5\% relative to the baseline across the sweep, whereas the false interruption rate remains below the baseline at every evaluated threshold.

At the adopted threshold of $\theta=0.7$, Pause Handling TR decreases by 26.6\% relative and User Interruption FI decreases from 18.3/h to 13.9/h, approximately a 24\% relative reduction. Turn Taking TR decreases by 0.4\%, and FC changes from 34.8/h to 34.9/h. The sensitivity curves therefore show that this configuration retains substantial pause-protection benefits with limited changes in timely takeover and false completions.

\section{Latency Analysis} \label{app:latency_analysis}

\subsection{Computational Cost}

We measure streaming inference time on a single NVIDIA H20 GPU with 96 GB memory, using one process without competing workloads. The benchmark comprises 100 recordings of 160s each, with three additional recordings used for warm-up and excluded from the statistics. We use the same inference configuration as the main evaluation, including streaming audio encoding, three-stream ASR, one-chunk look-ahead, non-speech gating, and the online state machine. 

Table~\ref{tab:latency_breakdown} reports the computational cost per 160ms chunk under sequential execution. The mean total runtime is 136.1ms, corresponding to a real-time factor (RTF) of 0.851, where RTF is defined as processing time divided by audio duration. The median and 95th-percentile runtimes are 133.1ms and 147.5ms, respectively. Whole-recording wall-clock measurements, including peripheral operations such as audio loading, yield a similar mean RTF of 0.852. The audio encoder and state predictor account for most of the computational cost. Mean runtime over successive 200-chunk intervals remains between 135.3ms and 137.9ms, showing no appreciable increase over the measured recording length with KV caching.

\begin{table}[htp]
\centering
\small
\begin{tabular}{lrrrr}
\toprule
\textbf{Component} & \textbf{Mean} & \textbf{Median} & \textbf{P95} & \textbf{Share} \\
 & \multicolumn{3}{c}{\textbf{Runtime (ms)}} & \textbf{(\%)} \\
\midrule
Audio encoder & 55.4 & 55.1 & 57.2 & 40.7 \\
Three-stream ASR & 22.1 & 19.7 & 30.2 & 16.3 \\
State predictor & 58.6 & 57.9 & 62.5 & 43.0 \\
\midrule
Total & 136.1 & 133.1 & 147.5 & 100.0 \\
\bottomrule
\end{tabular}
\caption{Per-chunk computational cost on a single H20 GPU under sequential execution. The state predictor includes tokenization, LLM inference, state classification, and controller processing. Total percentiles are computed from measured per-chunk totals.}
\label{tab:latency_breakdown}
\end{table}

\subsection{Potential Parallelization}

The audio encoder and ASR consume the same incoming audio independently, whereas the state predictor requires both outputs. Their parallel execution could therefore reduce computational cost. Under ideal overlap, running the encoder and ASR concurrently before state prediction gives

\begin{equation}
T_{\mathrm{parallel}}
\approx \max(55.4,22.1)+58.6
=114.0\ \mathrm{ms},
\end{equation}

\noindent corresponding to an RTF of approximately 0.71. Further overlapping frontend processing for the next chunk with state prediction for the current chunk gives an ideal steady-state processing interval of 58.6ms, or an RTF of approximately 0.37. This latter estimate concerns throughput rather than the latency of an individual chunk. Both estimates assume sufficient execution overlap and exclude resource contention and scheduling overhead.

\subsection{Deployment Optimization}
We further optimize deployment on an NVIDIA L20 GPU for online inference serving. Service-level measurements show a mean per-chunk processing time of 74.55ms with single-stream ASR, increasing to 118.27ms with three-stream ASR. Engineering optimizations, including improvements to the LLM forward pass, reduce its runtime from approximately 50ms to 25ms. The optimized three-stream system achieves a mean per-chunk processing time of 87ms, corresponding to an RTF of approximately 0.54.

\section{Ablation Studies}

\subsection{ASR Configuration}
\label{app:ablation_asr}

We examine the effect of ASR configuration by comparing two models trained on the same ten-subset corpus using the same training recipe: one uses causal160 ASR inputs, and the other uses three-stream staggered ASR. Both models are trained from the pretrained backbone without initialization from an existing turn-prediction checkpoint. We report chunk-level macro-F1 over \texttt{backchannel}, \texttt{complete}, and \texttt{incomplete}, using exact chunk matching without temporal tolerance.
We evaluate the models under two settings on Medical and SmoothConv. In the first setting, both receive common textual inputs obtained using Qwen3-ASR-1.7B and temporally aligned with Qwen3-Forced-Aligner. In the second, each model uses its corresponding streaming ASR configuration, assessing the complete system with matched training and inference inputs. As shown in Table~\ref{tab:ablation_asr}, neither configuration consistently outperforms the other under common aligned textual inputs. The three-stream model achieves slightly higher macro-F1 on Medical (0.6283 versus 0.6252), whereas the causal160 model performs slightly better on SmoothConv (0.5574 versus 0.5555). These results do not establish a uniform advantage from three-stream training alone.
With matched training and inference ASR configurations, the three-stream system achieves higher macro-F1 on both datasets. Medical improves from 0.6265 to 0.6301, while SmoothConv improves from 0.5571 to 0.5724, an absolute gain of 0.0153. The larger improvement on SmoothConv suggests that the benefit of staggered ASR varies across conversational settings. These results support evaluating the ASR frontend and state predictor jointly, although a single training run per configuration is insufficient to establish the statistical significance of the observed differences.

\begin{table}[htp]
\centering
\small
\begin{tabular}{lrr}
\toprule
\textbf{Evaluation set} &
\textbf{Causal160} &
\textbf{Three-stream} \\
\midrule
\multicolumn{3}{l}{\textit{Common aligned textual inputs}} \\
Medical & 0.6252 & \textbf{0.6283} \\
SmoothConv & \textbf{0.5574} & 0.5555 \\
\midrule
\multicolumn{3}{l}{\textit{Matched training and evaluation ASR}} \\
Medical & 0.6265 & \textbf{0.6301} \\
SmoothConv & 0.5571 & \textbf{0.5724} \\
\bottomrule
\end{tabular}
\caption{ASR configuration ablation using models trained on the same ten-subset corpus. Scores are exact-match chunk-level macro-F1 over the three event states. }
\label{tab:ablation_asr}
\end{table}

\subsection{Training Data Expansion}
\label{app:ablation_data}

We examine the effect of expanding the training corpus while retaining the three-stream ASR configuration and training recipe. The base model uses ten data subsets. The expanded model adds two batches of real user conversations and synthesized dialogues, while the final model additionally includes interfering-speech data. All three models are trained from the pretrained backbone for 15 epochs, with checkpoints selected using validation performance.

Table~\ref{tab:ablation_data} reports exact-match chunk-level macro-F1 over \texttt{backchannel}, \texttt{complete}, and \texttt{incomplete} on fixed evaluation sets. Corpus expansion produces small, mixed changes on these sets: SmoothConv improves from 0.5555 to 0.5625, whereas Medical decreases from 0.6283 to 0.6257. Adding interfering-speech data yields similar scores on Medical, SmoothConv, and DuplexConv. These results suggest that expansion broadly preserves performance on established domains, rather than producing uniform gains.

\begin{table}[htp]
\centering
\small
\begin{tabular}{lrrr}
\toprule
\textbf{Evaluation set} &
\textbf{Base} &
\textbf{Expanded} &
\textbf{Final} \\
\midrule
Medical & \textbf{0.6283} & 0.6257 & 0.6248 \\
SmoothConv & 0.5555 & \textbf{0.5625} & 0.5606 \\
DuplexConv & \textbf{0.5721} & 0.5715 & 0.5714 \\
\bottomrule
\end{tabular}
\caption{Training-data expansion ablation on fixed evaluation sets. Expanded adds real user recordings and synthesized dialogues; Final additionally includes interfering-speech data. Scores are exact-match chunk-level macro-F1 over the three event states. }
\label{tab:ablation_data}
\end{table}

The larger improvements occur on the newly introduced domains, as shown in Table~\ref{tab:ablation_new_domains}. Voice\_Assistant reports the arithmetic mean over the two newly introduced user-conversation evaluation subsets. Its macro-F1 increases from 0.5116 to 0.5629 after corpus expansion, while Dialogue\_syn improves from 0.4943 to 0.6981. Because real-data expansion and dialogue synthesis are introduced together, these gains reflect their combined contribution. For Dialogue\_noise, we average F1 over \texttt{complete} and \texttt{incomplete}, since this set contains no reference backchannels. The score increases from 0.2787 for the base model to 0.4728 for the final model. This comparison demonstrates improved prediction following corpus expansion.

\begin{table}[t!]
\centering
\small
\begin{tabular}{lrrr}
\toprule
\textbf{Evaluation set} &
\textbf{Base} &
\textbf{Expanded} &
\textbf{Final} \\
\midrule
Voice\_Assistant & 0.5116 & \textbf{0.5629} & 0.5578 \\
Dialogue\_syn & 0.4943 & \textbf{0.6981} & 0.6974 \\
Dialogue\_noise & 0.2787 &  & \textbf{0.4728} \\
\bottomrule
\end{tabular}
\caption{Performance on newly introduced domains across training-data configurations. Scores are exact-match chunk-level macro-F1 over the three event states, except for Dialogue\_noise, which averages only \texttt{complete} and \texttt{incomplete}.}
\label{tab:ablation_new_domains}
\end{table}

% \section{Example Appendix}
% \label{sec:appendix}

% This is an appendix.

\end{document}